\documentclass[journal]{IEEEtran}

\usepackage{amsmath,amssymb,amsfonts,bm,mathtools}
\usepackage{graphicx,tabularx}
\usepackage{booktabs}
\usepackage{multirow}
\usepackage{array}
\usepackage{cite}
\usepackage[hyphens]{url}

\usepackage{xcolor}
\usepackage[activate={true,nocompatibility},final,tracking=true,kerning=true,spacing=true]{microtype}

\newcommand{\R}{\mathbb{R}}

\newcommand{\diag}{\mathrm{diag}}
\urldef{\promarepo}\url{https://github.com/hhhur/ProMA}

\begin{document}
\bstctlcite{IEEEexample:BSTcontrol}

\title{ProMA: Measurement-Space Optimization for 3D Body Circumference Estimation From a Single Clothed Image and Biometric Prompts}

\author{Rui~Hu$^{1,2}$ and Shunbo~Hu$^{1,2,*}$\\[4pt]
{\normalsize $^{1}$Institute for the Conservation of Cultural Heritage, Shanghai University, Shanghai 200444, China}\\
{\normalsize $^{2}$Shanghai Swave Technology Co., Ltd., Shanghai 200444, China}%
\thanks{\emph{($^{*}$Corresponding author: Shunbo~Hu.)}}%
\thanks{E-mail: ruihu0925@gmail.com (Rui Hu) and shunbohu@shu.edu.cn (Shunbo Hu).}%
\thanks{Source code, pretrained checkpoints, deduplication audits, and raw-image evaluation scripts will be publicly available at \promarepo; mathematical audits, baseline tuning grids, and full statistical tables are provided in the Supplementary Material.}}

\markboth{ProMA preprint}%
{HU AND HU: PROMA: MEASUREMENT-SPACE OPTIMIZATION FOR 3D BODY CIRCUMFERENCE ESTIMATION}

\maketitle

\begin{abstract}
Estimating chest, waist, and hip circumferences from a single clothed photograph paired with self-reported height and weight is an ill-posed inverse problem: purely visual regressors suffer from perspective scale drift and garment inflation, image-free biometric models discard visible torso and pelvic cues, and multi-second keypoint fitting lacks safeguards against gross weight-entry errors. We present Promptable Measurement-Space Anthropometry, or ProMA, a feed-forward geometric optimization framework built on neutral SMPL-X atop a frozen vision transformer backbone. Rather than regressing unconstrained scalars or single-pass shape offsets, ProMA reconciles uncertain numeric biometric prompts, prompt-decoupled visual proportion priors, and dimorphic population statistics through a four-step damped Gauss--Newton layer over an analytical Cauchy convex-hull measurement operator trained via approximate implicit differentiation. Projected 3D measurement cross-sections guide anatomical spatial queries without external keypoint detectors, while a low-cost fail-safe counterfactual gate scales solver precisions only under high-confidence discrepancies and post-gate split-conformal intervals flag domain and protocol shifts. Across six public clothed benchmarks totaling 576 test subjects, ProMA achieves 29.61 mm macro-average and 26.98 mm subject-weighted circumference error on SMPLest-X-H in 140.9 ms per image, running 12.0 times faster than keypoint fitting while cutting 20 kg weight under-reporting error by 27.53 mm at 0.016 mm clean cost, and transfers to SMPLer-X-H32 at 29.71 mm.
\end{abstract}

\begin{IEEEkeywords}
3D human anthropometry, differentiable geometric optimization, implicit differentiation, spatial cross-attention, counterfactual gating, conformal prediction.
\end{IEEEkeywords}

\section{Introduction}
\label{sec:intro}

\IEEEPARstart{E}{stimating} metrically accurate chest, waist, and hip circumferences from a single casual clothed photograph is an ill-posed inverse problem in image processing and 3D computer vision. Non-contact anthropometry underpins online apparel sizing, where one garment grade spans only $40$--$60$~mm in torso perimeter, as well as ergonomic modeling and avatar creation~\cite{loper2015smpl,pavlakos2019smplx,choutas2022shapy,pujades2019virtualcaliper,chen2025focused}. Built on parametric body models such as SMPL~\cite{loper2015smpl} and SMPL-X~\cite{pavlakos2019smplx}, monocular mesh recovery~\cite{kanazawa2018hmr,li2022cliff,goel2023hmr2,yin2025smplestx,li2025hyre} aligns 2D silhouettes reliably under tight sportswear, yet recovering millimeter-accurate torso girths under coats, knitwear, dresses, and loose trousers alongside noisy user biometrics remains challenging.

A single uncalibrated clothed photograph leaves metric 3D body geometry under-constrained. Without camera depth, perspective projection couples global stature with viewing distance, inducing scale drift even when 2D contours align well, while loose garments inflate apparent torso width unevenly across body regions. In consumer sizing workflows, users rarely own tailor-tape girths yet almost always know their approximate stature $H$ and body mass $W$. Although $\{H, W\}$ constrain body volume and average trunk thickness, individuals of identical stature and mass can still differ markedly in upper-torso versus pelvic-and-hip distribution. Meanwhile, self-reported weights carry systematic bias~\cite{connor2007selfreport} and occasional entry errors exceeding $15$--$20$~kg. These realities motivate our central question: \emph{how can person-specific 3D body circumferences be recovered accurately from a single clothed photograph when monocular cues are ambiguous and user-supplied biometrics may be unreliable?}

\begin{figure}[!t]
    \centering
    \includegraphics[width=0.98\columnwidth]{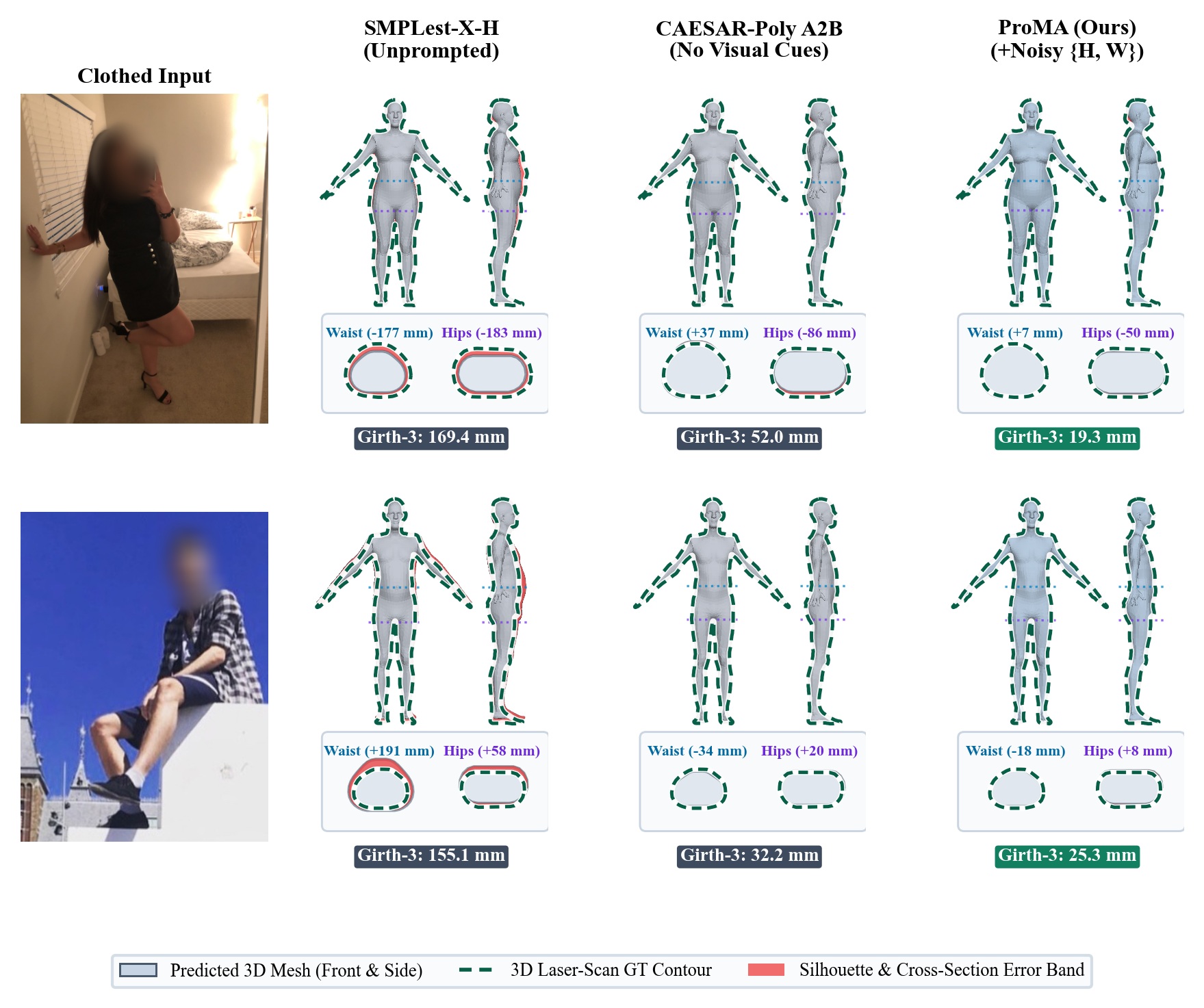}
    \caption{Complementary failure modes in clothed 3D anthropometry on face-blurred HBW-Val photographs. Unprompted SMPLest-X-H~\cite{yin2025smplestx} suffers scale drift and clothing inflation, while image-free CAESAR-Poly A2B misses individual pelvic and torso proportions when sex is omitted. Coral-red bands highlight silhouette and magnified top-down waist and hip cross-section discrepancies relative to dashed dark-green 3D laser-scan contours; uniform arm rotation is applied strictly for unobstructed 3D display while all metrics and cross-sections are evaluated on canonical T-pose meshes.}
    \label{fig:teaser}
\end{figure}

As shown in Fig.~\ref{fig:teaser}, existing methods fall into three paradigms with complementary limitations. Purely visual regressors~\cite{choutas2022shapy,bian2024shapeboost,patel2025camerahmr,wang2025prompthmr,yin2025smplestx,chen2025focused} infer body shape without metric biometric anchors and incur $56$--$127$~mm three-girth errors on clothed scans and smartphone photographs~\cite{choutas2022shapy,uniquedata2023body,udbiometrics2024body}. Image-free anthropometric regressors trained on 3D scan databases~\cite{robinette2002caesar,streuber2016bodytalk,choutas2022shapy,ludwig2024a2b} remove scale drift using $\{H, W\}$, yet collapse distinct android and gynoid body types onto a single conditional mean. Direct prompt-conditioned neural regression in scalar measurement space forfeits a coherent 3D body mesh, whereas feed-forward regression in PCA shape space must invert nonlinear volume and perimeter relationships without iterative residual feedback at inference time. Post-hoc iterative fitting such as SHAPify~\cite{ho2025phd} enforces anthropometric losses explicitly, but relies on external 2D keypoint detectors and multi-second optimization without learned under-clothing proportion priors or outlier protection.

Addressing these limitations within a fast feed-forward pipeline requires overcoming three coupled challenges. First, reconciling multi-source physical cues on a single 3D mesh is nontrivial because single-pass neural heads struggle to invert nonlinear 3D volume and convex-hull perimeter equations across arbitrary subsets of user prompts, whereas post-hoc linear blending of separate solver outputs breaks geometric consistency between the output mesh and reported circumferences. Second, extracting anatomical proportion cues beyond height and weight requires prompt-decoupled 3D-to-2D alignment; feeding user prompts directly into visual layers couples feature extraction to weight-entry errors and forces repeated backbone inference whenever prompts change. Third, safeguarding clean-input accuracy under severe weight errors precludes aggressive residual cutoffs or static Z-score rules, because loose outerwear inflation mimics under-reported mass in volume-residual space and degrades normal inputs by $8$--$10$~mm under domain shift.

We introduce \emph{Promptable Measurement-Space Anthropometry}, abbreviated as \emph{ProMA}, a unified measurement-space optimization and spatial attention framework on standard 10D neutral SMPL-X atop frozen public ViT-H backbones~\cite{yin2025smplestx,cai2023smplerx}. Throughout this paper, \emph{biometric prompts} denote numeric user-supplied attributes such as stature, body mass, and optional sex or waist tape rather than text tokens. The model comprises $1.00\mathrm{M}$ visual and fusion parameters paired with a $51.6\mathrm{K}$-parameter prompt gate, totaling $1.05\mathrm{M}$ trainable parameters. Ordered by algorithmic role and empirical effect size, our contributions are threefold:
\begin{itemize}
    \item \emph{Measurement-Space Damped Gauss--Newton Optimization:} We formulate an analytical 8D anthropometric measurement operator using Cauchy's integral-geometry support-width theorem with almost-everywhere Danskin convex-hull subgradients, coupled to a four-step damped Gauss--Newton layer trained via eigenvalue-floored approximate implicit differentiation. Iteratively enforcing multi-source measurement consistency on one 3D mesh lowers six-benchmark error by $7.07$--$10.72$~mm over direct neural heads and $2.05$~mm over zero-step anchor projection while running $12.0\times$ faster than keypoint fitting at $140.9$~ms per image on SMPLest-X-H.
    \item \emph{Prompt-Decoupled Anatomical Priors and Identifiability Audits:} We project 384 posed vertices from six canonical SMPL-X measurement rings onto the $16 \times 12$ feature grid to steer seven prompt-decoupled anatomical cross-attention queries without external keypoint detectors, providing interpretable torso alignment and boundary-aware shrinkage. Through factorial ablations, fixed-shape proportion interventions, controlled image-swapping audits, sex-conditioned evaluations, and $2{,}505$-subject BodyM~\cite{ruiz2022bodym} 3D-scan analyses, we separate implicit sex and somatotype calibration from within-$\{H, W\}$ individual discrimination and establish single-photo contour limits under casual clothing.
    \item \emph{Fail-Safe Counterfactual Gating and Domain-Shift Diagnostics:} We train a five-fold heteroscedastic counterfactual gain ensemble over physical and camera diagnostics as a zero-harm-first fail-safe guard, scaling visual and prompt precisions inside one solver pass only when uncertainty-penalized expected gain exceeds a validation margin and passes a physiological density-plus-tare check. Paired with post-gate split-conformal intervals, this layer mitigates gross weight-entry errors at negligible clean cost while surfacing cross-domain and scan-to-tape protocol shifts.
\end{itemize}

\section{Related Work}
\label{sec:related}

\subsection{Monocular 3D Human Shape and Anthropometry Under Clothing}
Parametric human mesh recovery built on SMPL~\cite{loper2015smpl} and SMPL-X~\cite{pavlakos2019smplx} progressed from keypoint-driven regression in HMR~\cite{kanazawa2018hmr} and SPIN~\cite{kolotouros2019spin} to perspective-aware cropping in CLIFF~\cite{li2022cliff} and CameraHMR~\cite{patel2025camerahmr}, dense UV representations in Pose2UV~\cite{huang2022pose2uv} and IUVD~\cite{li2024iuvd}, synthetic occlusion rendering in LASOR~\cite{yang2022lasor}, hybrid estimation in HYRE~\cite{li2025hyre}, and large vision transformers in HMR~2.0~\cite{goel2023hmr2}, SMPLest-X~\cite{yin2025smplestx}, SMPLer-X~\cite{cai2023smplerx}, NLF~\cite{sarandi2024nlf}, and FAB~\cite{cao2026fab}.

To improve clothed shape estimation, STRAPS~\cite{sengupta2020straps} introduced silhouette proxies, AGORA~\cite{patel2021agora} and BEDLAM~\cite{black2023bedlam} provided clothed 3D scan and cloth-simulated datasets, SHAPY~\cite{choutas2022shapy} connected linguistic attributes with virtual measurements on HBW, and ShapeBoost~\cite{bian2024shapeboost} factorized shape into bone lengths and part widths. Recently, Chen \emph{et al.}~\cite{chen2025focused} attached a convolutional bypass network to frozen SMPLer-X with a region-focused loss for ISO-8559 anthropometry. Without metric biometric anchors, however, purely visual models cannot resolve monocular depth--scale ambiguity from uncalibrated crops and do not handle noisy or corrupted user height and weight inputs.

\begin{figure*}[!t]
    \centering
    \includegraphics[width=0.98\textwidth]{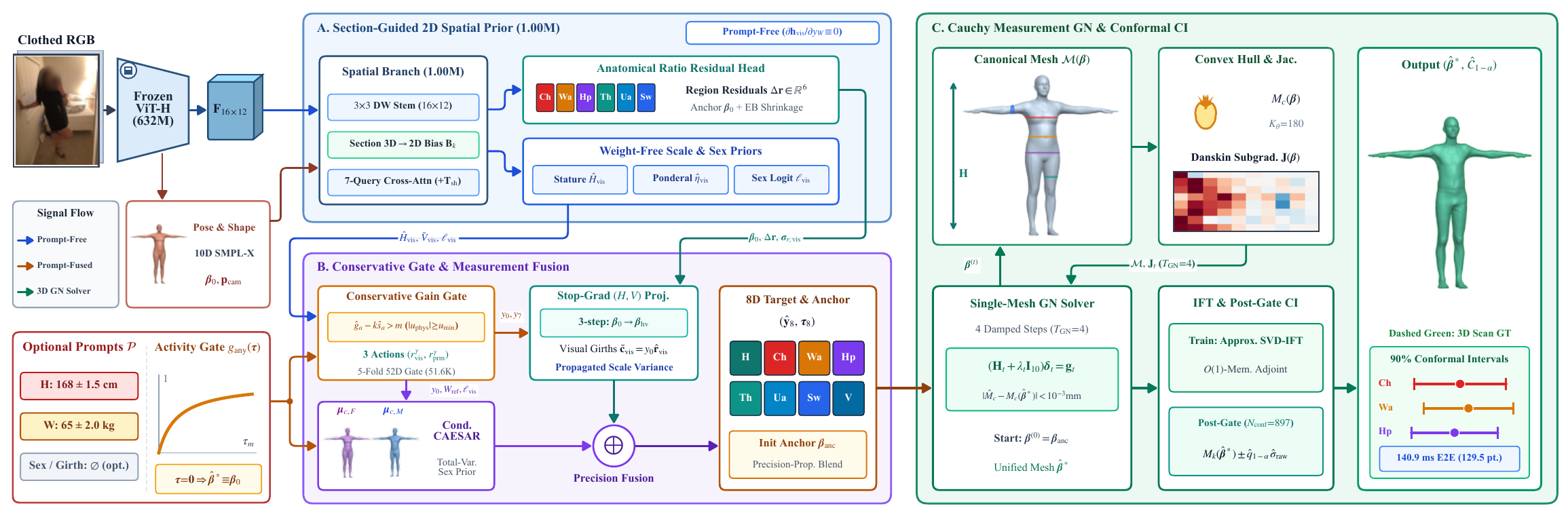}
    \caption{Overview of the ProMA architecture on standard 10D neutral SMPL-X, comprising a $1.00\mathrm{M}$-parameter spatial and fusion module plus a $51.6\mathrm{K}$-parameter prompt gate. Stage~A projects 384 vertices from six canonical measurement rings through backbone pose and camera parameters to guide seven prompt-free 2D spatial anatomy queries with $\partial \mathbf{h}_{\mathrm{vis}} / \partial y_W \equiv 0$, predicting stature-normalized regional ratio residuals alongside scale and sex priors. Stage~B scales visual and prompt precisions across three candidate actions via a five-fold heteroscedastic counterfactual gain ensemble, applies stop-gradient three-step $(H, V)$ anchor projection, and fuses Empirical-Bayes-shrunk visual ratios with conditional CAESAR dimorphic priors. Stage~C executes four single-mesh damped Gauss--Newton steps trained via approximate implicit differentiation and outputs post-gate split-conformal intervals in $140.9$~ms end-to-end on SMPLest-X-H.}
    \label{fig:arch}
\end{figure*}

\subsection{Biometric Conditioning and Post-Hoc Body Fitting}
Anthropometry-to-shape regression originated on CAESAR laser scans~\cite{robinette2002caesar}, including BodyTalk~\cite{streuber2016bodytalk}, Virtual Caliper~\cite{pujades2019virtualcaliper}, SHAPY polynomial regression~\cite{choutas2022shapy}, and neural A2B predictors~\cite{ludwig2024a2b}. Direct tape measurements reconstruct torso shape accurately when girths are known~\cite{ludwig2024a2b}, whereas consumer $\{H, W\}$ models cannot separate distinct chest-to-hip distributions at equal stature and mass. PromptHMR~\cite{wang2025prompthmr} conditions mesh recovery on text and boxes without metric stature or weight constraints, whereas PHD~\cite{ho2025phd} pairs a multi-frame point-diffusion prior with SHAPify fitting over OpenPose keypoints. On single clothed images, SHAPify-style fitting requires over $1.6$~s plus external keypoint detection and lacks weight-error gating. ProMA freezes official $632\mathrm{M}$-parameter SMPLest-X-H~\cite{yin2025smplestx} and links a keypoint-free spatial proportion head directly to an analytical measurement-space Gauss--Newton solver.

\subsection{Differentiable Solvers, Robust Gating, and Conformal Intervals}
Analytical inverse kinematics in HybrIK~\cite{li2021hybrik}, Gauss--Newton pose layers in IKOL~\cite{zhang2023ikol}, and implicit differentiation~\cite{blondel2022implicit} enable memory-efficient training through geometric optimization. Classical M-estimators~\cite{black1996unification} down-weight residuals monotonically by magnitude alone, yet in clothed anthropometry positive visual-minus-prompt volume residuals arise both under weight under-reporting and under bulky outerwear. ProMA therefore trains a counterfactual gain ensemble across clean, small-jitter, clothed-inflation, and severe-typo regimes to intervene selectively while preserving clean-input accuracy. Finally, whereas parametric mesh uncertainties~\cite{sengupta2021hierprob,dwivedi2024poco,kendall2017uncertainties} often miscalibrate out of sample, split-conformal prediction~\cite{vovk2005algorithmic,lei2018distribution,romano2019conformalized} calibrates empirical quantiles on untouched subjects; combining solver Laplace scales with post-gate split-conformal calibration diagnoses cross-domain uncertainty shifts transparently.

\section{Methodology}
\label{sec:method}

Fig.~\ref{fig:arch} overviews ProMA, which formulates clothed anthropometry as maximum-a-posteriori estimation of one 10D body shape $\hat{\bm{\beta}}^* \in \R^{10}$ whose analytical 3D measurements $\mathcal{M}(\bm{\beta}) \in \R^8$ reconcile uncertain numeric biometrics, prompt-free visual proportion priors, and dimorphic population statistics. From a clothed RGB crop $I \in \R^{3 \times 256 \times 192}$, a frozen ViT-H mesh backbone~\cite{yin2025smplestx} extracts spatial features $\mathbf{F}_{\mathrm{raw}} \in \R^{1280 \times 16 \times 12}$, ten shape tokens $\mathbf{T}_{\mathrm{sh}} \in \R^{10 \times 512}$, pose and camera parameters $\mathbf{p}_{\mathrm{cam}} \in \R^{135}$, and initial neutral shape $\bm{\beta}_0 \in \R^{10}$. Stage~A projects 384 posed vertices from six canonical measurement rings onto the $16 \times 12$ grid to steer seven prompt-free anatomical queries predicting regional ratio residuals alongside scale and sex priors. Stage~B routes optional prompts $\mathcal{P} = \{(y_m, \tau_m)\}$ at precisions $\tau_m = \sigma_m^{-2} \ge 0$ through a conservative counterfactual gate, applies stop-gradient $(H, V)$ projection, and fuses visual ratios with conditional CAESAR priors into 8D target $(\hat{\mathbf{y}}_8, \bm{\tau}_8)$ and anchor $\bm{\beta}_{\mathrm{anc}}$. Stage~C runs four damped Gauss--Newton steps over analytical Danskin subgradients to output $\hat{\bm{\beta}}^*$ and split-conformal intervals $\hat{\mathcal{C}}_{1-\alpha}$. Equations use $\mathrm{cm}$, $\mathrm{L}$, and $\mathrm{kg}$, whereas Section~\ref{sec:exp} reports errors in $\mathrm{mm}$; all constants and loss weights appear in Supplementary Table~XV.

\subsection{Analytical Cauchy Measurement Operator and Implicit Solver}
\label{subsec:prelim}

In canonical neutral T-pose, SMPL-X maps $\bm{\beta} \in \R^{10}$ linearly to $N_v = 10{,}475$ vertices $\mathbf{V}(\bm{\beta}) = \bar{\mathbf{V}} + \sum_{d=1}^{10} \beta_d \mathbf{S}_d$. Soft tailor tapes wrap around the exterior convex hull of anatomical cross-sections rather than non-convex skin concavities. Although any predicted $\bm{\beta}$ yields a valid 3D mesh, single-pass neural regression in PCA shape space does not iteratively reconcile resulting mesh measurements against uncertain multi-source observations at inference time. We therefore construct an analytical 8D anthropometric measurement operator $\mathcal{M}: \R^{10} \to \R^8$:
\begin{equation}
    \mathcal{M}(\bm{\beta}) = \big[H,\, C_{\mathrm{ch}},\, C_{\mathrm{wa}},\, C_{\mathrm{hp}},\, C_{\mathrm{th}},\, C_{\mathrm{ua}},\, S_{\mathrm{sw}},\, V_{\mathrm{vol}}\big]^\top,
    \label{eq:m8}
\end{equation}
comprising stature $H$, five convex-hull circumferences across chest, waist, hips, mid-thigh, and upper arm, lateral shoulder span $S_{\mathrm{sw}}$, and enclosed volume $V_{\mathrm{vol}}$. Using canonical SHAPY landmark planes~\cite{choutas2022shapy} at coordinate $q_c(\bm{\beta}) = \bar{q}_c + \mathbf{s}_{q,c}^\top \bm{\beta}$ along normal axis $n_c \in \{x, y\}$, we restrict candidate crossing edges $\mathcal{E}_c(\bm{\beta})$ to each part's canonical band so every slice isolates a single connected component: T-pose torso bands naturally exclude horizontal arms, mid-thigh is confined to the left leg $x > 0$, and upper arm is bounded to a unilateral sleeve box. Each edge $e=(u,v) \in \mathcal{E}_c(\bm{\beta})$ intersects plane $c$ at $\mathbf{x}_e(\bm{\beta}) = (1 - t_e)\mathbf{V}_{u,\parallel} + t_e\mathbf{V}_{v,\parallel} \in \R^2$ with $t_e = (q_c - V_{u,n_c}) / (V_{v,n_c} - V_{u,n_c})$. By Cauchy's perimeter theorem of integral geometry~\cite{santalo2004integral}, the 2D convex-hull perimeter of $\{\mathbf{x}_e\}$ equals $\pi$ times its mean directional support width, which composite trapezoidal quadrature across $K_\theta = 180$ uniform angles $\mathbf{u}_j = [\cos(\pi j / K_\theta), \sin(\pi j / K_\theta)]^\top$ approximates within $<0.03$~mm discretization error via batched matrix multiplication without discrete per-sample vertex sorting:
\begin{equation}
    M_c(\bm{\beta}) \approx \frac{100\,\pi}{K_\theta} \sum_{j=0}^{K_\theta - 1} \Big( \max_{e \in \mathcal{E}_c} \mathbf{u}_j^\top \mathbf{x}_e(\bm{\beta}) - \min_{e \in \mathcal{E}_c} \mathbf{u}_j^\top \mathbf{x}_e(\bm{\beta}) \Big).
    \label{eq:cauchy}
\end{equation}
Denoting active extremal edges $e_j^+ = \arg\max_e \mathbf{u}_j^\top \mathbf{x}_e$ and $e_j^- = \arg\min_e \mathbf{u}_j^\top \mathbf{x}_e$, Danskin's envelope theorem~\cite{danskin1966theory} yields the almost-everywhere analytical subgradient for all five convex-hull circumferences:
\begin{align}
    \mathbf{g}_e &= \frac{100\,\pi}{K_\theta} \sum_{j=0}^{K_\theta - 1} \big(\mathbb{I}[e = e_j^+] - \mathbb{I}[e = e_j^-]\big)\mathbf{u}_j, \nonumber \\
    \frac{\partial M_c}{\partial \bm{\beta}} &= \sum_{e=(u,v) \in \mathcal{E}_c} \Big[ (1-t_e)\mathbf{g}_e^\top \mathbf{S}_{u,\parallel} + t_e \mathbf{g}_e^\top \mathbf{S}_{v,\parallel} \nonumber \\
    &\quad + \delta_e \big(\mathbf{s}_{q,c}^\top - (1-t_e)\mathbf{S}_{u,n_c} - t_e\mathbf{S}_{v,n_c}\big) \Big],
    \label{eq:danskin_jac}
\end{align}
where $\delta_e = \mathbf{g}_e^\top (\mathbf{V}_{v,\parallel} - \mathbf{V}_{u,\parallel}) / (V_{v,n_c} - V_{u,n_c})$. Shoulder span $S_{\mathrm{sw}}$ uses $2$~mm softmax extrema smoothing. Exact divergence-theorem mesh volume $V_{\mathrm{vol}}(\bm{\beta})$ is evaluated for visual initialization, calibration, and final readout, whereas the four inner Gauss--Newton steps substitute its second-order Taylor polynomial $\tilde{V}_{\mathrm{vol}}(\bm{\beta})$ expanded at $\bm{\beta} = \mathbf{0}$ for rapid Jacobian assembly.

Given precision-weighted 8D targets $(\hat{\mathbf{y}}_8, \bm{\tau}_8)$, prompt-activity factor $g_{\mathrm{any}} \in [0, 1]$, and shape anchor $\bm{\beta}_{\mathrm{anc}}$ from Stage~B, Stage~C solves a surface-regularized nonlinear least-squares objective for $\hat{\bm{\beta}}^*$. Let $\mathbf{G}_{\mathrm{surf}}$ denote the area-weighted vertex displacement Gram matrix outside measurement bands weighted by $\lambda_{\mathrm{surf}} = 25$ to suppress non-physical off-band deformation, $\lambda_{\mathrm{reg}} > 0$ a learned regularization scale, $\mathbf{R} = \lambda_{\mathrm{reg}}(\lambda_{\mathrm{surf}}\mathbf{G}_{\mathrm{surf}} + 0.04\,\mathbf{I}_{10})$, and $\mathbf{r}_{\mathrm{rhs}} = \mathbf{R}\bm{\beta}_{\mathrm{anc}}$:
\begin{equation}
    \mathcal{E}(\bm{\beta}; \bm{\Theta}) = \frac{1}{2}\big\|\mathcal{M}(\bm{\beta}) - \hat{\mathbf{y}}_8\big\|_{\diag(g_{\mathrm{any}}\bm{\tau}_8)}^2 + \frac{1}{2}\bm{\beta}^\top \mathbf{R}\bm{\beta} - \mathbf{r}_{\mathrm{rhs}}^\top \bm{\beta}.
    \label{eq:gn_obj}
\end{equation}
When no user prompts are supplied so that $\bm{\tau} = \mathbf{0}$ and $g_{\mathrm{any}} = 0$, Stages~B and~C bypass target fusion with $\bm{\beta}_{\mathrm{anc}} \equiv \bm{\beta}_0$ and return $\hat{\bm{\beta}}^* \equiv \bm{\beta}_0$ identically with zero drift. For $g_{\mathrm{any}} > 0$, $T_{\mathrm{GN}} = 4$ damped Gauss--Newton steps start from $\bm{\beta}^{(0)} = \bm{\beta}_{\mathrm{anc}}$, evaluate $\mathbf{J}_t = \partial \mathcal{M}(\bm{\beta}^{(t)}) / \partial \bm{\beta}$ via (\ref{eq:danskin_jac}), and solve $(\mathbf{J}_t^\top \diag(g_{\mathrm{any}}\bm{\tau}_8)\mathbf{J}_t + \mathbf{R} + \lambda_t\mathbf{I}_{10})\bm{\delta}_t = -\nabla_{\bm{\beta}}\mathcal{E}(\bm{\beta}^{(t)})$, accepting energy-decreasing updates within box bounds $|\beta_d| \le \beta_{\max}$ with $\beta_{\max} = 5.5$. Unlike post-hoc linear blending of separate visual-trusted and prompt-trusted predictions, fusing all precisions prior to (\ref{eq:gn_obj}) guarantees that reported circumferences equal $\mathcal{M}(\hat{\bm{\beta}}^*)$ on one unified 3D mesh. During training, gradients propagate through $\hat{\bm{\beta}}^* = \bm{\beta}^{(4)}$ via eigenvalue-floored approximate implicit differentiation~\cite{blondel2022implicit} at $\mathbf{g}(\hat{\bm{\beta}}^*, \bm{\Theta}) = \nabla_{\bm{\beta}}\mathcal{E} \approx \mathbf{0}$ over interior coordinates $|\hat{\beta}^*_d| < \beta_{\max}$:
\begin{equation}
    \big[\mathbf{H}_*\big]_{\ge \mu_{\min}}\mathbf{v} = -\nabla_{\hat{\bm{\beta}}^*}\mathcal{L}, \quad
    \nabla_{\bm{\Theta}}\mathcal{L} = \left(\frac{\partial \mathbf{g}(\hat{\bm{\beta}}^*, \bm{\Theta})}{\partial \bm{\Theta}}\right)^{\!\top} \mathbf{v},
    \label{eq:ift}
\end{equation}
where $[\mathbf{H}_*]_{\ge \mu_{\min}} = \mathbf{U}\max(\bm{\Lambda}, \mu_{\min})\mathbf{U}^\top$ floors symmetric Gauss--Newton Hessian eigenvalues at $\mu_{\min} = 10^{-3}$, matching exact unrolled backpropagation within $0.59\%$--$1.59\%$ relative $\ell_2$ error and $0.9999$ cosine similarity in Supplementary Section~S3.

\subsection{Section-Guided Spatial Proportion Prior}
\label{subsec:asca}

Stage~A extracts all visual priors solely from $(I, \bm{\beta}_0, \mathbf{p}_{\mathrm{cam}})$ without accessing user prompts, ensuring $\partial \mathbf{h}_{\mathrm{vis}} / \partial y_W \equiv 0$. Official SMPLest-X camera parameters $\mathbf{c} = [t_x, t_y, c_z]^\top$ decode to metric translation $\mathbf{t}_{\mathrm{cam}} = [t_x, t_y, K_z \mathrm{sigm}(c_z)]^\top$ with logistic sigmoid $\mathrm{sigm}(\cdot)$ and focal constant $K_z = \sqrt{5000^2 \cdot 2.5^2 / (256 \cdot 192)} \approx 56.38$~m, and 6D joint rotations reshape column-wise into $3 \times 2$ bases before Gram--Schmidt orthogonalization. Guided by ten-seed factorial ablations in Section~\ref{subsec:ablation}, Stage~A uses a compact $1.00\mathrm{M}$-parameter single spatial branch without global-pooling or silhouette-strip branches.

A $1 \times 1$ stem with separable row and column positional embeddings projects $\mathbf{F}_{\mathrm{raw}}$ to $d = 160$ channels, followed by a $3 \times 3$ depthwise-separable residual block producing $\mathbf{Z}_{2\mathrm{D}} \in \R^{d \times 16 \times 12}$. Flattening $\mathbf{Z}_{2\mathrm{D}}$ into $192$ patch tokens and appending the $10$ projected shape tokens forms visual memory $\mathbf{M}_{\mathrm{vis}} \in \R^{202 \times d}$. Seven learnable anatomical queries $\mathbf{Q}_0 \in \R^{7 \times d}$, comprising six regional queries aligned with $(C_{\mathrm{ch}}, C_{\mathrm{wa}}, C_{\mathrm{hp}}, C_{\mathrm{th}}, C_{\mathrm{ua}}, S_{\mathrm{sw}})$ and one global scale query, attend to $\mathbf{M}_{\mathrm{vis}}$ through two Pre-LN four-head cross-attention layers.

To direct each regional query toward the 2D image projection of its 3D measurement cross-section without external keypoint detectors, we introduce a \emph{3D-to-2D measurement-section attention bias}. On the canonical SMPL-X template, we pre-sample $N_r = 64$ angularly ordered vertices per region, totaling $384$ vertices within axial half-widths of $2.8$--$3.2$~cm around chest, waist, and hip planes and $3.8$--$5.5$~cm around thigh, upper-arm, and shoulder bands. At runtime, lightweight 22-joint forward kinematics and linear blend skinning pose only these $384$ vertices under $(\bm{\beta}_0, \mathbf{p}_{\mathrm{cam}})$ in under $0.1$~ms and project them via $\mathbf{t}_{\mathrm{cam}}$ onto normalized crop coordinates $\{\mathbf{u}_{k,r}\}_{r=1}^{64} \subset [0, 1]^2$, yielding in-frame visibility $q_k \in [0, 1]$. For patch center $\mathbf{g}_{p} \in [0, 1]^2$ across $p \in \{1, \dots, 192\}$ and minimum squared ring distance $d_{k,p}^2 = \min_{r} \|\mathbf{g}_p - \mathbf{u}_{k,r}\|_2^2$, the spatial log-attention bias is
\begin{align}
    B_{k,p} &= q_k\,\max\!\left(-7.5,\, -\frac{d_{k,p}^2}{2\sigma_{\mathrm{geo}}^2}\right), \nonumber \\
    \mathbf{A}^{(\ell)}_k &= \mathrm{Softmax}\!\left(\frac{\mathbf{q}_k \mathbf{K}^\top}{\sqrt{d_h}} + \lambda_\ell \tilde{\mathbf{B}}_k\right),
    \label{eq:section_bias}
\end{align}
with bandwidth $\sigma_{\mathrm{geo}} = 0.11$, where $\tilde{\mathbf{B}}_k \in \R^{202}$ assigns zero bias to the $10$ shape tokens while leaving the seventh global query unconstrained, and $\lambda_\ell = \mathrm{softplus}(\tilde{\lambda}_\ell)$ for $\ell \in \{1, 2\}$ are learnable layer weights.

From output queries $\mathbf{Q}_2 \in \R^{7 \times d}$, regional queries $k \in \{1,\dots,6\}$ predict bounded stature-normalized ratio residuals $\Delta r_k = \Delta_r \tanh(\psi_{r,k}(\mathbf{q}_{2,k}))$ with $\Delta_r = 0.05$. Aggregating $\mathrm{vec}(\mathbf{Q}_2)$ with projected $[\bm{\beta}_0, \mathbf{p}_{\mathrm{cam}}]$ yields spatial summary $\mathbf{h}_{\mathrm{sp}} \in \R^d$, which predicts bounded visual stature with $\Delta_H = 20$~cm, Rohrer ponderal index relative to $\eta_0 = V_0 / (H_0/100)^3$ with $\Delta_\eta = 6.0\;\mathrm{L/m^3}$, and biological sex log-odds:
\begin{align}
    \hat{\eta}_{\mathrm{vis}} &= \eta_0 + \Delta_\eta\tanh(\mathbf{w}_\eta^\top \mathbf{h}_{\mathrm{sp}} + b_\eta), \nonumber \\
    \hat{H}_{\mathrm{vis}} &= H_0 + \Delta_H\tanh(\mathbf{w}_H^\top \mathbf{h}_{\mathrm{sp}} + b_H), \quad
    \ell_{\mathrm{vis}} = \mathbf{w}_s^\top \mathbf{h}_{\mathrm{sp}} + b_s.
    \label{eq:img_priors}
\end{align}
To avoid applying conflicting proportion updates across both $\bm{\beta}$ and $\Delta\mathbf{r}$, the visual shape anchor remains fixed at $\bm{\beta}_0$. Under close-up framing or partial crop truncation quantified by border proximity $b_{\mathrm{cu}}(\mathbf{u}, \mathbf{p}_{\mathrm{cam}})$, Empirical-Bayes shrinkage parameters $(\lambda_r, \kappa_{\mathrm{cu}})$ fitted strictly on held-out validation data contract $\Delta\mathbf{r} \leftarrow \lambda_r \Delta\mathbf{r}$ and interpolate section-guided with unguided query outputs near crop edges.

\subsection{Conservative Counterfactual Gate and Precision Fusion}
\label{subsec:fusion}

Stage~B fuses visual priors with user prompts in physical measurement space while guarding against gross weight-entry errors. Stop-gradient spatial and framing summaries feed a lightweight calibration head predicting $\sigma_{H,\mathrm{vis}}$, $\sigma_{\eta,\mathrm{vis}}$, $\bm{\sigma}_{r,\mathrm{vis}} \in \R^6$, representation floor $\bm{\sigma}_{\mathrm{rep}} \in \R^8$, and anchor regularization scale $\lambda_{\mathrm{reg}}$.

\emph{1) Baseline Stature--Volume Precision Fusion:} For active prompts with total precision $\tau_{\mathrm{tot}} = \sum_m \tau_m > 0$, smooth activity indicator $g_{\mathrm{any}} = \tau_{\mathrm{tot}} / (\tau_{\mathrm{tot}} + 10^{-4})$ and visual stature precision $\tau_{H,\mathrm{vis}} = g_{\mathrm{any}}\sigma_{H,\mathrm{vis}}^{-2}$ yield fused stature precision $\tau_0 = \tau_H + \tau_{H,\mathrm{vis}}$ and target $y_0 = (\tau_H y_H + \tau_{H,\mathrm{vis}}\hat{H}_{\mathrm{vis}})/\tau_0$. Visual volume $\tilde{V}_{\mathrm{vis}} = \hat{\eta}_{\mathrm{vis}}(y_0 / 100)^3$ carries propagated variance $\sigma_{V,\mathrm{vis}}^2 = ((y_0 / 100)^3 \sigma_{\eta,\mathrm{vis}})^2 + (3\tilde{V}_{\mathrm{vis}} / y_0)^2 \sigma_{y_0}^2$ and baseline precision $\tau_{V,\mathrm{vis}}^{(0)} = g_{\mathrm{any}}\sigma_{V,\mathrm{vis}}^{-2}$. At nominal human density $\rho_0 = 1.01\;\mathrm{kg/L}$ with learned inter-subject density spread $\sigma_\rho$, a weight prompt $(y_W, \tau_W)$ with activity $a_W = \tau_W / (\tau_W + 10^{-2})$ defines prompt volume $V_p = y_W / \rho_0$, variance $\sigma_{V,p}^2 = (\tau_W^{-1} + (y_W \sigma_\rho)^2)/\rho_0^2$, and baseline precision $\tau_{V,p}^{(0)} = a_W \sigma_{V,p}^{-2}$.

\emph{2) Conservative Counterfactual Prompt Gate:} When $\tilde{V}_{\mathrm{vis}}$ and $V_p$ disagree strongly, residual magnitude alone cannot separate user weight under-reporting from loose-clothing silhouette inflation. We define $K = 3$ precision-scaling actions $(r_{\mathrm{vis},a}, r_{\mathrm{prm},a}) \in \{(1.00, 0.030),\, (0.15, 1.000),\, (0.25, 0.025)\}$, representing trusting visual volume, trusting the weight prompt under heavy visual occlusion, and retreating toward population priors. The gate takes a 52D physical and camera diagnostic vector $\bm{\phi} \in \R^{52}$. This vector summarizes pure-visual and stature-conditioned volume Z-scores, a physiological Z-score $u_{\mathrm{phys}}$ accounting for $3.0$~kg garment tare and $0.045$~kg/L density variation, visual declothing shift $\hat{\eta}_{\mathrm{vis}} - \eta_0$, 3D root orientation, normalized inverse camera depth, prompt-activity indicators, regional visual uncertainties, query attention entropies, and projected section visibility statistics. Over $\bm{\phi}$, a five-fold subject-disjoint ensemble of skip-connected heteroscedastic MLPs totaling $51.6\mathrm{K}$ parameters predicts the counterfactual three-girth error reduction $\mu_{a,f}(\bm{\phi}) = e_{\mathrm{base}} - e_a$ and aleatoric standard deviation $\sigma_{a,f}(\bm{\phi})$ in millimeters for each action $a \in \{1, 2, 3\}$ relative to baseline Gaussian fusion.

Let $\hat{g}_a = \frac{1}{5}\sum_{f=1}^5 \mu_{a,f}$ and $\hat{s}_a = \sqrt{\frac{1}{4}\sum_{f=1}^5 (\mu_{a,f} - \hat{g}_a)^2 + \frac{1}{5}\sum_{f=1}^5 \sigma_{a,f}^2 + \epsilon_s}$ denote the ensemble mean gain and total uncertainty. A physiological guard $c_{\mathrm{phys}}(a) = \mathbb{I}[a = 2 \vee |u_{\mathrm{phys}}| \ge u_{\min}]$ restricts candidate actions to the feasible set $\mathcal{A}_{\mathrm{feas}} = \{a \in \{1,2,3\} : c_{\mathrm{phys}}(a) = 1\}$, preventing normal $\pm 2$--$5$~kg mass and clothing fluctuations from triggering prompt rejection while leaving occlusion-driven visual attenuation unobstructed. Selecting $a^* = \arg\max_{a \in \mathcal{A}_{\mathrm{feas}}} (\hat{g}_a - k_{\mathrm{std}}\hat{s}_a)$ defines conservative gain $g_{\mathrm{safe}} = \hat{g}_{a^*} - k_{\mathrm{std}}\hat{s}_{a^*}$, and continuous log-precision scaling with strength $\gamma \in [0, 1]$ gives
\begin{align}
    \gamma &= \mathbb{I}\big[g_{\mathrm{safe}} > m\big]\,\min\!\left(1,\, \frac{g_{\mathrm{safe}} - m}{\Delta_{\mathrm{ramp}}}\right), \nonumber \\
    \tau_{V,\mathrm{vis}} &= r_{\mathrm{vis},a^*}^{\gamma}\,\tau_{V,\mathrm{vis}}^{(0)}, \qquad
    \tau_{V,p} = r_{\mathrm{prm},a^*}^{\gamma}\,\tau_{V,p}^{(0)}.
    \label{eq:cons_gate}
\end{align}
Operating parameters $(k_{\mathrm{std}}, m, u_{\min}) = (1.0, 12\;\mathrm{mm}, 2.0)$ with ramp $\Delta_{\mathrm{ramp}} = 15$~mm are locked on the development composite under normal-input cost $\le 0.08$~mm, small-offset cost $\le 0.12$~mm, and normal trigger rate $\le 1\%$. Fused volume $y_7 = (\tau_{V,p}V_p + \tau_{V,\mathrm{vis}}\tilde{V}_{\mathrm{vis}}) / \tau_7$ at precision $\tau_7 = \tau_{V,p} + \tau_{V,\mathrm{vis}}$ sets reference mass $W_{\mathrm{ref}} = \rho_0 y_7$.

\emph{3) Stop-Gradient $(H,V)$ Anchor Projection and Conditional CAESAR Fusion:} Because torso proportions scale non-isometrically with body mass index, we apply a stop-gradient three-step $2 \times 10$ rank-2 Gauss--Newton projection from $\bm{\beta}_0$ onto $(y_0, y_7)$ in under $0.05$~ms to obtain scale-aligned shape $\bm{\beta}_{\mathrm{hv}}$. Adding Stage~A's proportion residuals onto $\mathbf{r}_{\mathrm{hv}} = \mathcal{M}_{2:7}(\bm{\beta}_{\mathrm{hv}})/M_1(\bm{\beta}_{\mathrm{hv}})$ forms visual ratios $\hat{\mathbf{r}}_{\mathrm{vis}} = \max(r_{\min}, \mathbf{r}_{\mathrm{hv}} + \Delta\mathbf{r})$ with $r_{\min} = 0.05$ and visual girth targets $\tilde{\mathbf{c}}_{\mathrm{vis}} = g_{\mathrm{any}}(y_0 \hat{\mathbf{r}}_{\mathrm{vis}}) + (1 - g_{\mathrm{any}})\mathcal{M}_{2:7}(\bm{\beta}_{\mathrm{hv}})$ with precision $\bm{\tau}_{c,\mathrm{vis}} = g_{\mathrm{any}} r_{\mathrm{vis},a^*}^\gamma / ((y_0\bm{\sigma}_{r,\mathrm{vis}})^2 + \hat{\mathbf{r}}_{\mathrm{vis}}^2 \sigma_{y_0}^2)$. All training gradients flow cleanly through $\hat{\mathbf{r}}_{\mathrm{vis}}$ and $(\hat{H}_{\mathrm{vis}}, \hat{\eta}_{\mathrm{vis}})$ via (\ref{eq:ift}). Combining visual sex log-odds $\ell_{\mathrm{vis}}$, Gaussian stature log-likelihood ratio $\ell_H$, and optional sex prompt $\tau_{\mathrm{sex}}y_{\mathrm{sex}}$ gives posterior male probability $p_{\mathrm{male}} = \mathrm{sigm}(\ell_{\mathrm{vis}} + \ell_H + \tau_{\mathrm{sex}}y_{\mathrm{sex}})$. Evaluating female and male CAESAR polynomials~\cite{robinette2002caesar,choutas2022shapy} at $(y_0, W_{\mathrm{ref}})$ yields sex-specific measurement means $\bm{\mu}_{c,g}$ and shape anchors $\bm{\beta}_{\mathrm{pop},g}$, from which the law of total variance gives population mean $\bm{\mu}_{c,\mathrm{pop}}$ and variance $\bm{\sigma}_{c,\mathrm{pop}}^2$:
\begin{align}
    \bm{\mu}_{c,\mathrm{pop}} &= (1 - p_{\mathrm{male}})\bm{\mu}_{c,F} + p_{\mathrm{male}}\bm{\mu}_{c,M}, \nonumber \\
    \bm{\sigma}_{c,\mathrm{pop}}^2 &= \big(\bm{\sigma}_{c,0} \odot \bm{\gamma}_{\mathrm{pop}}\big)^2 + \sum_{g \in \{F,M\}} p_g \left(\frac{\partial \bm{\mu}_{c,g}}{\partial W}\right)^{\!2} \frac{\rho_0^2}{\tau_7} \nonumber \\
    &\quad + p_{\mathrm{male}}(1 - p_{\mathrm{male}})(\bm{\mu}_{c,M} - \bm{\mu}_{c,F})^2.
    \label{eq:caesar_meas}
\end{align}
Inverse-variance fusion of $\tilde{\mathbf{c}}_{\mathrm{vis}}$, $\bm{\mu}_{c,\mathrm{pop}}$, and any direct tape prompts yields $(\hat{\mathbf{y}}_8, \bm{\tau}_8)$ alongside blended anchor $\bm{\beta}_{\mathrm{anc}} = (1 - w_{\mathrm{pop}})\bm{\beta}_{\mathrm{hv}} + w_{\mathrm{pop}}\bm{\beta}_{\mathrm{pop}}$ weighted by mean torso precision ratio $w_{\mathrm{pop}} = \bar{\tau}_{c,\mathrm{pop}} / (\bar{\tau}_{c,\mathrm{vis}} + \bar{\tau}_{c,\mathrm{pop}})$ for Stage~C optimization in (\ref{eq:gn_obj}).

\subsection{Post-Gate Split-Conformal Intervals and Staged Training}
\label{subsec:conformal_train}

To quantify predictive uncertainty under domain shift without altering point estimates, we combine the solver's local Laplace covariance at $\hat{\bm{\beta}}^*$ with post-gate split-conformal calibration~\cite{vovk2005algorithmic,lei2018distribution}. Combining propagated geometric variance $[\mathbf{J}_*(\mathbf{H}_* + \mu_{\min}\mathbf{I}_{10})^{-1}\mathbf{J}_*^\top]_{kk}$ with a learned non-negative representational residual scale $\bm{\sigma}_{\mathrm{rep}} \in \R_+^8$ defines per-measurement scale $\hat{\sigma}_{\mathrm{raw},k} = \sqrt{[\mathbf{J}_*(\mathbf{H}_* + \mu_{\min}\mathbf{I}_{10})^{-1}\mathbf{J}_*^\top]_{kk} + \sigma_{\mathrm{rep},k}^2}$. Given empirical $(1 - \alpha)$ rank quantiles $\hat{q}_{1-\alpha,k}^{(r)}$ calibrated separately per prompt regime $r$ on untouched hold-out subjects, the prediction interval for measurement $k$ is $\hat{\mathcal{C}}_{1-\alpha,k} = [M_k(\hat{\bm{\beta}}^*) - \hat{q}_{1-\alpha,k}^{(r)}\hat{\sigma}_{\mathrm{raw},k},\, M_k(\hat{\bm{\beta}}^*) + \hat{q}_{1-\alpha,k}^{(r)}\hat{\sigma}_{\mathrm{raw},k}]$.

To prevent calibration or quantile leakage, we partition our $5{,}989$-subject corpus strictly by subject ID into $4{,}198$ point-fitting subjects, $716$ calibration-fitting subjects, $178$ untouched calibration-validation subjects, and $897$ untouched conformal hold-out subjects. Training proceeds in four decoupled phases. First, the $969.5\mathrm{K}$ spatial point parameters train for $8$ epochs on the point-fitting split with post-solver Smooth-$\ell_1$ measurement loss, $0.25$-weighted shape loss, regional ratio loss, scale losses, and sex cross-entropy. Second, with point weights frozen, the $27.3\mathrm{K}$ fusion-scale parameters train for $6$ epochs on the calibration-fitting split under post-solver measurement loss plus $0.05\,\mathcal{L}_{\mathrm{NLL}}^\eta$, locking checkpoints and Empirical-Bayes scalars on the development composite weighting AGORA-Val by $0.45$, HuMMan-Val21 by $0.30$, and calibration-validation by $0.25$. Third, the five-fold counterfactual gain ensemble cross-validates on the calibration-fitting split across clean prompts, $\pm 6$~kg density jitter, clothed inflation negative controls, regional feature dropout, and $\pm 11$--$24$~kg bidirectional weight typos via asymmetric MSE plus heteroscedastic Gaussian NLL before locking $(k_{\mathrm{std}}, m, u_{\min})$ on the development composite. Finally, with all point, fusion, and gate weights frozen, $\bm{\sigma}_{\mathrm{rep}}$ fits post-gate residuals and $\hat{q}_{1-\alpha,k}^{(r)}$ is evaluated once per hold-out subject across $266$ same-domain AGORA subjects and all $897$ multi-corpus subjects.

\section{Experiments}
\label{sec:exp}

\subsection{Experimental Setup and Clothed Benchmarks}
\label{subsec:datasets}

\emph{Training Corpus and Native-SMPL Label Alignment:} Our training and calibration corpus spans $35{,}529$ clothed crops from $5{,}989$ unique subjects across $1{,}876$ AGORA-Train subjects~\cite{patel2021agora}, $4{,}018$ wide-view BEDLAM continuous body shapes sampled with balanced high-BMI weight~\cite{black2023bedlam}, and $95$ HuMMan-Train subjects after removing $950$ width-stretched copies~\cite{cai2022humman}. Converting multi-view native SMPL meshes indirectly to SMPL-X prior to virtual measurement introduces $+16.6$~mm chest and $+10.2$~mm waist bias. We therefore compute all HuMMan training, calibration, and test measurements directly on native SMPL meshes before fitting neutral 10D SMPL-X targets. All 3DPW sequences are excluded from training and validation.

\emph{Pretraining Coverage and Split Provenance:} Both unmodified official ViT-H backbones, primary SMPLest-X-H~\cite{yin2025smplestx} and secondary SMPLer-X-H32~\cite{cai2023smplerx}, include AGORA, BEDLAM, HuMMan, and 3DPW in their public pretraining, leaving HBW-Val and RealBody-24 unseen. Earlier prototype iterations evaluated all six benchmarks diagnostically, exposing the HuMMan cross-model label bias, a gate camera-depth decoding sign, and high-BMI under-sampling. For our final native-SMPL-aligned corpus and all $150$ ten-seed checkpoints, BEDLAM-OOD-200 comprises five held-out close-up scenes strictly disjoint from training, calibration, and model selection with minimum 10D shape distance $0.2504$ from the entire $5{,}989$-subject corpus, while single-branch parsimony, Empirical-Bayes scalars, and gate thresholds were locked solely on the held-out development composite under a uniform $1.20$ crop expansion factor. Zero subject IDs overlap across splits; in 10D shape space, $71/300$ AGORA-Test-300 and $18/37$ HuMMan-37 subjects fall within $\ell_2 < 0.25$ of a training subject, versus zero on BEDLAM-OOD-200, 3DPW-Test, and HBW-Val.

\emph{Six Public Clothed Benchmarks:} We evaluate six public cohorts: (1)~\emph{AGORA-Test-300}~\cite{patel2021agora}, $300$ balanced subjects across $1{,}500$ five-view renders; (2)~\emph{BEDLAM-OOD-200}~\cite{black2023bedlam}, $200$ balanced subjects across $800$ close-up renders from five held-out scenes; (3)~\emph{HuMMan-37}~\cite{cai2022humman}, $37$ studio subjects across $1{,}110$ frames; (4)~\emph{3DPW-Test}~\cite{vonmarcard20183dpw}, $5$ outdoor actors across $1{,}649$ frames; (5)~\emph{HBW-Val}~\cite{choutas2022shapy}, $10$ laser-scanned validation subjects across $705$ casual photographs; and (6)~\emph{RealBody-24}~\cite{uniquedata2023body,udbiometrics2024body}, $24$ subjects across $48$ smartphone photos with physical scale weights and close-up-verified manual tailor-tape girths, plus a 14-subject verified subset excluding $10$ upstream review-tagged subjects. Only RealBody-24 provides physical scale weights and tape labels; the five scan cohorts draw noisy prompts via $W = 1.01\,V + \epsilon_W$ with $\sigma_H = 1.5$~cm and $\sigma_W = 2.0$~kg across $R = 25$ deterministic draws.

\begin{table*}[!t]
\centering
\caption{Ten-Seed Circumference Accuracy ($\mathrm{Girth\text{-}3}$ MAE in mm, Paired Subject 95\% Bootstrap Differences) and Unified Three-Draw 3D Surface Error ($\mathrm{P2P}_{20\mathrm{K}}$ in mm) Across Six Public Clothed Benchmarks on Frozen Official SMPLest-X-H}
\label{tab:main_sota}
\scriptsize
\setlength{\tabcolsep}{0pt}
\begin{tabular*}{\textwidth}{@{\extracolsep{\fill}}lccccccccccc}
\toprule
 & \multicolumn{7}{c}{Subject-Equal Three-Girth MAE $\mathrm{Girth\text{-}3} \downarrow$ (mm, $\{H,W\}$ Prompts)} & \multicolumn{4}{c}{Unified 3-Draw $\mathrm{P2P}_{20\mathrm{K}} \downarrow$ (mm)} \\
\cmidrule(lr){2-8} \cmidrule(lr){9-12}
Method (Frozen SMPLest-X-H) & AGORA & BEDLAM & HuMMan & 3DPW$^\ddagger$ & HBW$^\ddagger$ & RealBody$^\ddagger$ & Avg6 & AG. & BED. & HuM. & HBW \\
 & ($300$) & ($200$) & ($37$) & ($5$) & ($10$) & ($24$) & (Macro) & ($300$) & ($200$) & ($37$) & ($10$) \\
\midrule
\multicolumn{12}{l}{\emph{Unprompted Monocular 3D Human Mesh Recovery ($\emptyset$)}} \\
SMPLest-X-H ($\emptyset$)~\cite{yin2025smplestx} & 127.03 & 98.22 & 72.32 & 46.38 & 81.44 & 116.97 & 90.39 & 29.08 & 25.82 & 31.14 & 26.16 \\
ShapeBoost ($\emptyset$)~\cite{bian2024shapeboost} & -- & -- & 48.90 & -- & 63.83 & 85.28 & -- & -- & -- & 21.89 & 26.77 \\
\midrule
\multicolumn{12}{l}{\emph{Image-Free Biometric Regression ($\{H,W\}$ Prompts Only, Zero Image Input)}} \\
CAESAR-Poly (A2B)~\cite{choutas2022shapy,ludwig2024a2b} & 31.06 & 47.03 & 20.34 & 17.76 & 42.67 & 47.89 & 34.46 & 9.38 & 11.47 & 13.05 & 12.62 \\
Same-Corpus $\{H,W\}$ MLP & $\mathbf{18.26{\pm}0.26}$ & $41.58{\pm}0.84$ & $23.37{\pm}0.46$ & $25.00{\pm}1.36$ & $49.35{\pm}1.06$ & $48.58{\pm}0.75$ & 34.36 & \textbf{7.04} & 12.89 & 13.77 & 14.17 \\
\midrule
\multicolumn{12}{l}{\emph{Visual-Anchor Geometric Optimization ($\{H,W\}$ Prompts + Image Backbone / 2D Keypoints)}} \\
Ordinary 10D GN ($\bm{\beta}_0$ Anchor) & 34.50 & 42.51 & 38.94 & 16.48 & 45.62 & 47.30 & 37.56 & 10.80 & 11.66 & 14.76 & 13.10 \\
Ratio 10D GN ($\bm{\beta}_0$ Anchor) & 34.01 & 42.49 & 39.14 & 16.62 & 45.59 & 46.58 & 37.40 & 10.35 & 11.55 & 14.57 & 12.79 \\
Backbone+A2B $\to$ Ord.\ GN & 30.15 & 43.30 & 26.41 & \textbf{15.23} & 42.61 & 44.12 & 33.64 & 9.27 & 10.94 & \textbf{12.55} & 12.39 \\
ShapeBoost $\to$ Ord.\ GN~\cite{bian2024shapeboost} & -- & -- & 28.52 & -- & 39.53 & 47.49 & -- & -- & -- & 14.56 & 13.71 \\
ShapeBoost+A2B $\to$ Ord.\ GN~\cite{bian2024shapeboost} & -- & -- & 21.34 & -- & 38.36 & \textbf{42.56} & -- & -- & -- & 13.18 & 12.34 \\
SHAPify-Style 2D-KP Fit~\cite{ho2025phd} & -- & -- & -- & -- & 45.02 / 41.48 & -- & -- & -- & -- & -- & 12.42 / \textbf{12.03} \\
\midrule
\textbf{ProMA (Ours, $1.05\mathrm{M}$)} & $19.13{\pm}0.51$ & $\mathbf{37.69{\pm}0.71}$ & $\mathbf{19.74{\pm}0.30}$ & $19.25{\pm}0.49$ & $\mathbf{37.73{\pm}0.64}$ & $44.14{\pm}1.94$ & \textbf{29.61} & 7.45 & \textbf{10.12} & 14.46 & 13.49 \\
\midrule
$\Delta$ vs.\ Best Comparator & $+0.87$ & $\mathbf{-3.89^*}$ & $-0.60$ & $+4.02$ & $-0.63$ & $+1.58$ & $\mathbf{-4.03}$ & $+0.41$ & $-0.82$ & $+1.91$ & $+1.46$ \\
\quad {\tiny 95\% Subject Bootstrap CI} & {\tiny $[+0.1,+1.7]$} & {\tiny $[-6.1,-1.7]$} & {\tiny $[-1.8,+0.6]$} & {\tiny $[+2.1,+6.0]$} & {\tiny $[-4.3,+3.1]$} & {\tiny $[-4.7,+7.2]$} & {\tiny $[-5.2,-2.9]$} & -- & -- & -- & -- \\
\bottomrule
\end{tabular*}
\par\vspace{2pt}{\footnotesize Negative $\Delta$ denotes lower error for ProMA than the column's strongest external baseline: $\{H,W\}$ MLP on AGORA and BEDLAM, CAESAR A2B on HuMMan, Backbone+A2B$\to$GN on 3DPW and Avg6, and hybrid ShapeBoost+A2B$\to$Ord.\ GN on HBW and RealBody. $^*$Significant after 38-test step-down Holm--Bonferroni control ($13/38$ significant wins, $0/38$ significant losses at $\alpha = 0.05$). $^\ddagger$Small cohorts ($N \in \{5, 10, 24\}$) have limited multiplicity-adjusted sign-flip power; non-significance does not imply equivalence.}
\end{table*}

\emph{Metrics, Statistical Protocol, and Baselines:} Primary accuracy is subject-equal three-girth MAE $\mathrm{Girth\text{-}3}$ across chest, waist, and hips in millimeters, paired with unified three-draw 20,000-point surface error $\mathrm{P2P}_{20\mathrm{K}}$. Alongside macro-average $\mathrm{Avg6}$, we report the $576$-subject micro-average, the $234$-subject cross-domain out-of-distribution micro-average over BEDLAM-OOD-200, HBW-Val, and RealBody-24, and the $34$-subject backbone-unseen real-photo average. All ProMA variants train across ten seeds $2027$--$2036$ and report single-model mean $\pm$ SD; ablations use 20,000-resample hierarchical bootstrap CIs, while external baseline comparisons apply 20,000-permutation two-sided subject sign-flip tests with step-down Holm--Bonferroni control across all $38$ tests in Supplementary Section~S2. Every $\{H,W\}$-conditioned baseline shares identical prompt draws and nominal density $\rho_0 = 1.01$~kg/L, spanning CAESAR-Poly A2B~\cite{choutas2022shapy,ludwig2024a2b}, a five-seed Same-Corpus $\{H,W\}$ MLP, interior-tuned Ordinary 10D GN and Ratio 10D GN anchored at $\bm{\beta}_0$, hybrid Backbone+A2B $\to$ Ord.\ GN anchored at $0.5(\bm{\beta}_0 + \bm{\beta}_{\mathrm{A2B}})$, official ShapeBoost~\cite{bian2024shapeboost} on HuMMan-37, HBW-Val, and RealBody-24 unprompted or coupled to our $\{H,W\}$ GN solver alone or blended with $\bm{\beta}_{\mathrm{A2B}}$, and a verified SMPL-X adaptation of SHAPify-style 2D keypoint fitting~\cite{ho2025phd} achieving $36.5$~m median depth and $5.5$~px median OpenPose-25 reprojection error on HBW-Val.

\begin{figure*}[!t]
    \centering
    \includegraphics[width=0.96\textwidth]{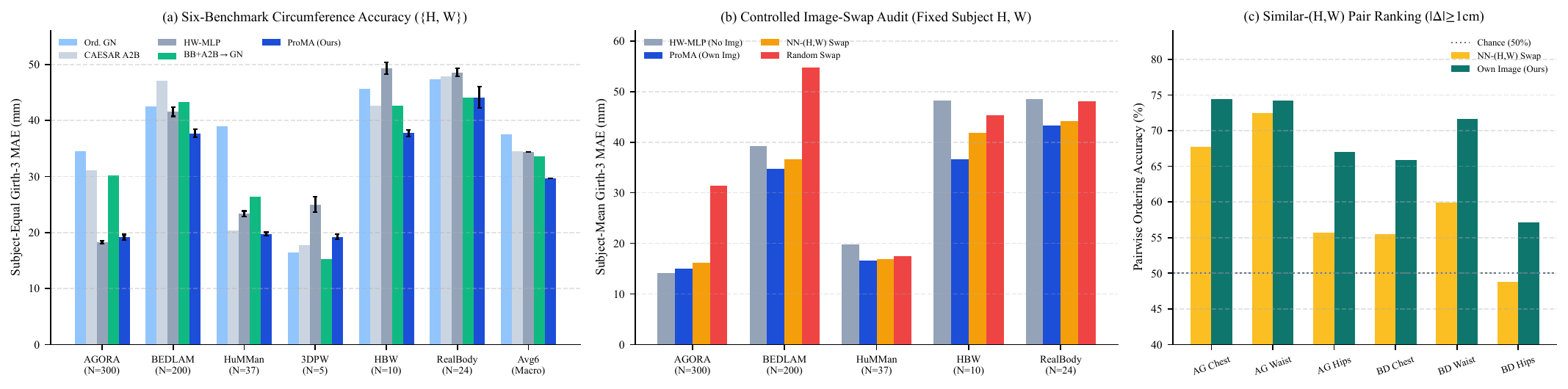}
    \caption{Multi-benchmark circumference accuracy and controlled visual attribution for ProMA. (a) Subject-equal $\mathrm{Girth\text{-}3}$ MAE across all six benchmarks and macro-average $\mathrm{Avg6}$. (b) Controlled image-swap audit holding each subject's own $\{H,W\}$ fixed while replacing image inputs with the nearest-$\{H,W\}$ neighbor or a random subject. (c) Pairwise girth ordering accuracy among matched-$\{H,W\}$ subject pairs within $2$~cm and $2$~kg with true girth difference $\ge 1$~cm on AGORA-300 and BEDLAM-OOD-200.}
    \label{fig:pareto}
\end{figure*}

\subsection{Comparison With Existing Methods}
\label{subsec:sota}

Table~\ref{tab:main_sota} and Fig.~\ref{fig:pareto}(a) compare ProMA against unprompted, image-free, and visual-anchor methods on frozen SMPLest-X-H, while Table~\ref{tab:smplerx_gen} evaluates cross-backbone generalization on frozen SMPLer-X-H32~\cite{cai2023smplerx}.

\begin{table}[!t]
\centering
\caption{Cross-Backbone Ten-Seed Generalization on Official Frozen SMPLer-X-H32 ($\mathrm{Girth\text{-}3}$ MAE in mm, $\{H,W\}$ Prompts)}
\label{tab:smplerx_gen}
\scriptsize
\setlength{\tabcolsep}{0pt}
\begin{tabular*}{\columnwidth}{@{\extracolsep{\fill}}lccccccc}
\toprule
Method (SMPLer-X-H32) & AG. & BED. & HuM. & 3DPW & HBW & RB24 & Avg6 \\
\midrule
SMPLer-X-H32 ($\emptyset$)~\cite{cai2023smplerx} & 156.0 & 101.8 & 67.1 & 50.2 & 69.7 & 94.5 & 89.88 \\
Ordinary 10D GN ($\bm{\beta}_0$) & 30.38 & 42.10 & 30.94 & 17.00 & 39.22 & 45.83 & 34.25 \\
Backbone+A2B $\to$ GN & 28.20 & 43.21 & 23.21 & \textbf{15.65} & 39.78 & \textbf{44.17} & 32.37 \\
\midrule
\textbf{ProMA (Ours, $1.17\mathrm{M}$)} & \textbf{19.08} & \textbf{38.81} & \textbf{18.21} & 20.39 & \textbf{36.52} & 45.27 & \textbf{29.71} \\
\bottomrule
\end{tabular*}
\par\vspace{2pt}{\footnotesize All $43{,}266$ training and evaluation crops are re-extracted via unmodified official SMPLer-X-H32, whose pretraining covers AGORA, BEDLAM, HuMMan, and 3DPW while leaving HBW and RealBody-24 unseen. Full diagnostics appear in Supplementary Table~XIII.}
\end{table}

\emph{Overall Accuracy and Backbone Transfer:} Among methods evaluated across all six benchmarks on SMPLest-X-H, ProMA ranks first under every multi-cohort aggregation: six-benchmark macro $\mathrm{Avg6}$ reaches $29.61$~mm, lowering error by $4.03$--$4.85$~mm relative to Backbone+A2B $\to$ GN, Same-Corpus $\{H,W\}$ MLP, and CAESAR A2B; the $576$-subject micro-average reaches $26.98$~mm, outperforming $\{H,W\}$ MLP at $28.55$~mm by $1.57$~mm with 95\% CI $[-2.54, -0.63]$~mm at unadjusted $p = 0.0015$ and Backbone+A2B $\to$ GN at $35.15$~mm by $8.17$~mm; and the $234$-subject cross-domain out-of-distribution micro-average reaches $38.35$~mm, beating $\{H,W\}$ MLP at $42.63$~mm by $4.28$~mm with CI $[-6.37, -2.26]$~mm. On the $34$-subject backbone-unseen real-photo subset, ProMA reaches $42.25$~mm, outperforming $\{H,W\}$ MLP at $48.80$~mm and CAESAR A2B at $46.36$~mm at unadjusted $p < 0.04$ and leading Backbone+A2B $\to$ GN at $43.68$~mm by $1.43$~mm with CI $[-5.02, +1.84]$~mm, while trailing real-photo hybrid ShapeBoost+A2B $\to$ Ord.\ GN at $41.32$~mm by $0.93$~mm. Across the 38-test Holm--Bonferroni external baseline family, ProMA records $13$ significant wins and $0$ significant losses, leading every baseline on training-disjoint BEDLAM-OOD-200 by at least $3.89$~mm at $p_{\mathrm{Holm}} < 0.05$. Coupling ShapeBoost~\cite{bian2024shapeboost} to our $\{H,W\}$ Ordinary GN solver cuts its unprompted error by $20.4$--$37.8$~mm, yet ProMA outperforms ShapeBoost $\to$ Ord.\ GN on all three real-human cohorts, including an $8.78$~mm margin at $p_{\mathrm{Holm}} = 0.0019$ on HuMMan-37, and leads SHAPify-style fitting by $3.75$--$7.29$~mm on HBW-Val; blending ShapeBoost with CAESAR A2B still leaves ProMA ahead on HuMMan-37 and HBW-Val, with a non-significant $+1.58$~mm gap at $p = 0.63$ on RealBody-24. Re-extracting all $43{,}266$ crops with frozen SMPLer-X-H32 in Table~\ref{tab:smplerx_gen} yields $29.71$~mm macro error, beating same-backbone Backbone+A2B $\to$ GN by $2.66$~mm.

\emph{Cohort-Level Behavior on Remaining Benchmarks:} Inspecting the three cohorts without a raw ProMA lead clarifies how visual priors and biometric prompts interact. On in-distribution AGORA-Test-300, Same-Corpus $\{H,W\}$ MLP benefits from matching fixed-density training mass statistics, edging ProMA by $0.87$~mm without statistical significance at $p_{\mathrm{Holm}} = 0.68$, yet falls $3.89$--$11.62$~mm behind ProMA under perspective and clothing shift on BEDLAM-OOD-200 and HBW-Val. On five-actor 3DPW-Test, ProMA trails Backbone+A2B $\to$ GN by $+4.02$~mm with paired subject bootstrap CI $[+2.1, +6.0]$~mm while outperforming image-free $\{H,W\}$ MLP by $5.75$~mm: because $N=5$ bounds exact two-sided sign-flip $p$-values from below at $2/32 = 0.0625$, 3DPW carries zero Holm sign-flip power, and SMPLest-X-H pretraining directly on 3DPW makes static $\bm{\beta}_0$ anchoring favorable once $\{H,W\}$ fix scale. On physical-weight and manual-tape RealBody-24, ProMA beats both image-free baselines by $3.75$--$4.44$~mm, matches Backbone+A2B $\to$ GN within $0.02$~mm, and lies within statistical noise of ShapeBoost+A2B $\to$ Ord.\ GN before tape-offset calibration.

\emph{3D Surface Trade-Off:} On unified three-draw $\mathrm{P2P}_{20\mathrm{K}}$ vertex error in Table~\ref{tab:main_sota}, ProMA halves unprompted backbone error and leads on BEDLAM-OOD-200 at $10.12$~mm, yet trails by $0.41$--$1.91$~mm on AGORA, HuMMan, and HBW. Optimizing 10D neutral SMPL-X parameters specifically for torso convex-hull perimeters trades slight limb and extremity surface accuracy for tighter trunk circumferences.

\begin{figure*}[!t]
    \centering
    \includegraphics[width=0.96\textwidth]{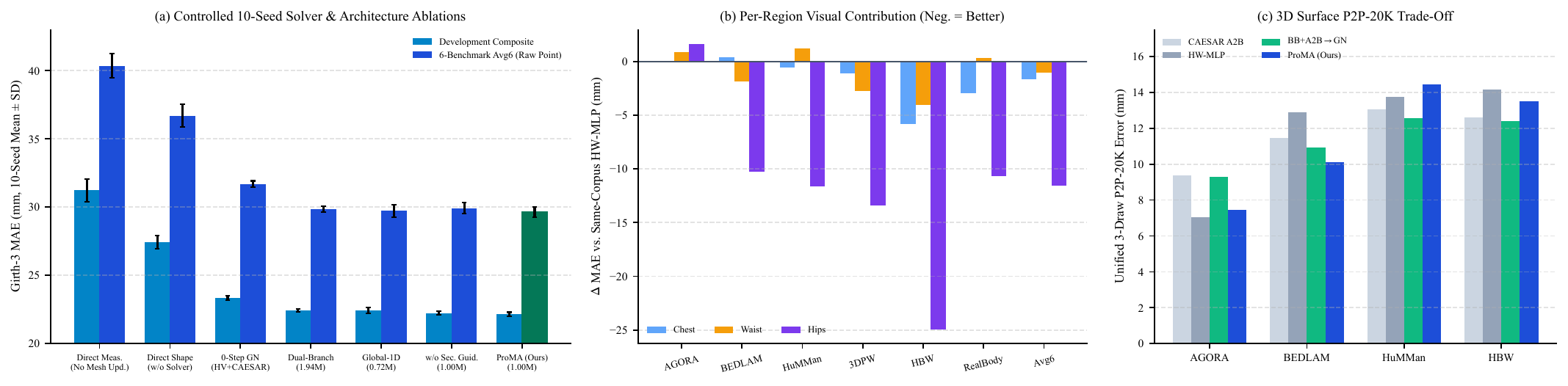}
    \caption{Controlled ten-seed component ablations, regional visual attribution, and 3D surface trade-offs. (a) Seven-step solver and spatial architecture staircase on the held-out development composite and six-benchmark $\mathrm{Avg6}$ without gating. (b) Per-region $\Delta\mathrm{MAE}$ of ProMA relative to Same-Corpus $\{H,W\}$ MLP showing hip-dominated visual gains. (c) Unified three-draw $\mathrm{P2P}_{20\mathrm{K}}$ 3D vertex error across four scan benchmarks.}
    \label{fig:pnp}
\end{figure*}

\begin{table*}[!t]
\centering
\caption{Controlled Ten-Seed Solver and Spatial Architecture Ablations Under Shared Spatial Encoder and Matched Optimization Protocol Across Six Benchmarks ($90$ Checkpoints, Seeds 2027--2036, Raw Point Models Prior to EB Shrinkage and Gate, Exact Volume; $\mathrm{Girth\text{-}3}$ MAE in mm With Hierarchical 95\% Bootstrap CIs)}
\label{tab:ablation}
\scriptsize
\setlength{\tabcolsep}{0pt}
\begin{tabular*}{\textwidth}{@{\extracolsep{\fill}}lccccccccccc}
\toprule
Solver / Spatial Variant (10 Seeds) & Params & Dev.\ $\downarrow$ & Avg6 $\downarrow$ & AG. & BED. & HuM. & 3DPW & HBW & RB24 & $\Delta$Avg6 & 95\% Hier.\ CI \\
\midrule
Direct Measurement MLP (w/o Mesh Update) & 0.99M & $31.24{\pm}0.83$ & $40.36{\pm}0.87$ & 26.55 & 56.80 & 23.27 & 28.19 & 52.06 & 55.27 & $\mathbf{+10.72}$ & $\mathbf{[+8.06,+13.45]}$ \\
w/o Measurement Solver (Direct 10D $\Delta\bm{\beta}$ MLP) & 0.99M & $27.43{\pm}0.49$ & $36.71{\pm}0.83$ & 20.10 & 49.10 & 22.70 & 26.34 & 49.11 & 52.88 & $\mathbf{+7.07}$ & $\mathbf{[+5.06,+9.14]}$ \\
w/o Iterative GN ($0$-Step HV+CAESAR Anchor) & 1.00M & $23.34{\pm}0.16$ & $31.69{\pm}0.23$ & 24.38 & 40.92 & 21.80 & \textbf{18.47} & 39.62 & 44.95 & $\mathbf{+2.05}$ & $\mathbf{[+1.62,+2.51]}$ \\
Dual-Branch Fusion (Global + Spatial + Strip2D) & 1.94M & $22.43{\pm}0.11$ & $29.84{\pm}0.21$ & 19.02 & 37.73 & 19.88 & 19.62 & 38.43 & 44.38 & $+0.21$ & $[-0.15,+0.58]$ \\
Global-1D Pooling Only (w/o 2D Spatial Queries) & 0.72M & $22.44{\pm}0.21$ & $29.72{\pm}0.44$ & 19.32 & 38.41 & \textbf{19.14} & 19.54 & 38.42 & \textbf{43.49} & $+0.09$ & $[-0.33,+0.50]$ \\
Spatial Queries w/o Section Guidance & 1.00M & $22.23{\pm}0.15$ & $29.93{\pm}0.38$ & 19.23 & 37.54 & 19.73 & 19.77 & \textbf{37.60} & 45.69 & $\mathbf{+0.29}$ & $\mathbf{[+0.06,+0.53]}$ \\
\textbf{ProMA (Spatial + Section Guidance + 4-Step GN, Ours)} & \textbf{1.00M} & $\mathbf{22.15{\pm}0.15}^\dagger$ & $\mathbf{29.63{\pm}0.39}$ & \textbf{19.05} & \textbf{37.48} & 19.74 & 19.54 & 37.65 & 44.35 & \textbf{Ref.\ (Selected)} & -- \\
\midrule
\multicolumn{12}{l}{\emph{Auxiliary Parsimony and Pre-Projection Controls (Unselected on Development Composite)}} \\
\quad $+$ Silhouette Strip2D Bottleneck ($+0.37\mathrm{M}$) & 1.37M & $22.11{\pm}0.20$ & $29.52{\pm}0.36$ & 18.87 & 37.64 & 19.35 & 19.20 & 37.73 & 44.31 & $-0.12$ (n.s.) & $[-0.38,+0.14]$ \\
\quad Surface-Regularized Tikhonov $(H,V)$ Pre-Proj. & 1.00M & $22.13{\pm}0.15$ & $29.60{\pm}0.40$ & 18.91 & 37.34 & 19.77 & 19.60 & 37.59 & 44.40 & $-0.03$ (n.s.) & $[-0.11,+0.02]$ \\
\bottomrule
\end{tabular*}
\par\vspace{2pt}{\footnotesize Positive $\Delta\mathrm{Avg6}$ denotes higher error than selected raw point ProMA ($29.635$~mm raw $\to 29.596$~mm with EB close-up shrinkage $\to 29.612$~mm with full gate in Table~\ref{tab:main_sota}). Boldface marks the lowest error within the seven-row core progression. $^\dagger$Selected via our pre-declared development parsimony rule ($\Delta\mathrm{Dev} = +0.038 \le 0.05$~mm vs.\ $+$\texttt{Strip2D}, cutting $27.5\%$ parameters; seed 95\% CI $[-0.09, +0.16]$ exceeds $0.05$~mm, reflecting parsimony selection rather than statistical non-inferiority). All $150$ checkpoints across $15$ variants appear in Supplementary Table~VIII.}
\end{table*}

\subsection{Solver and Spatial Architecture Ablations}
\label{subsec:ablation}

Table~\ref{tab:ablation} and Fig.~\ref{fig:pnp}(a) evaluate controlled ten-seed variants sharing the same spatial encoder, data sampler, and optimizer schedule, with all $150$ checkpoints across $15$ variants listed in Supplementary Table~VIII.

\emph{1) Role of the 3D Manifold and Iterative Measurement-Space Optimization:} Both direct neural baselines in rows 1--2 receive $\{H,W\}$ prompts alongside identical 160D section-guided features and converge well in-distribution, with Direct 10D $\Delta\bm{\beta}$ MLP reaching $20.10$~mm on AGORA-Test-300 ahead of $31.06$~mm for CAESAR A2B. Across all six benchmarks, however, predicting 8D measurement increments without mesh updates incurs $40.36$~mm macro $\mathrm{Avg6}$ and direct $\Delta\bm{\beta}$ regression incurs $36.71$~mm, trailing ProMA by $10.72$ and $7.07$~mm across all ten seeds and lagging image-free $\{H,W\}$ MLP because feed-forward residuals anchored on $\bm{\beta}_0$ inherit $49.1$--$56.8$~mm monocular perspective and clothing scale drift on BEDLAM-OOD, HBW-Val, and RealBody-24. Stop-gradient $(H,V)$ physical projection and conditional CAESAR priors in the zero-step anchor immediately eliminate that drift to $31.69$~mm, surpassing $\{H,W\}$ MLP by $2.67$~mm, while four damped Gauss--Newton steps further cut $\mathrm{Avg6}$ by $2.05$~mm to $29.63$~mm across all ten seeds, including $5.33$~mm on AGORA and $3.44$~mm on BEDLAM. Because both fast rank-2 and Tikhonov $(H,V)$ pre-projections run stop-gradient on $\bm{\beta}_0$ while gradients flow through (\ref{eq:ift}), they converge closely at $29.63$ and $29.60$~mm, confirming that accuracy gains arise from iterative measurement-space optimization.

\emph{2) 3D-to-2D Section Guidance and Single-Branch Parsimony:} Adding 384-vertex 3D-to-2D measurement-section guidance onto unguided spatial queries lowers $\mathrm{Avg6}$ by $0.29$~mm with hierarchical 95\% CI $[-0.53, -0.06]$~mm, improving RealBody-24 from $45.69$ to $44.35$~mm, and yields a $0.39$~mm gain when paired with Strip2D in Supplementary Table~VIII. Compared with $1.94\mathrm{M}$ Dual-Branch fusion and $0.72\mathrm{M}$ Global-1D pooling, our $1.00\mathrm{M}$ spatial branch improves the held-out development composite across all ten paired seeds by $0.28$ and $0.30$~mm, respectively, while showing no statistically significant difference from Global-1D on test $\mathrm{Avg6}$ at $\Delta\mathrm{Avg6} = +0.09$~mm with CI $[-0.33, +0.50]$~mm. Because Global-1D attains lower error on HuMMan and RealBody individually, the dominant test-time accuracy improvement comes from Stage~C measurement-space optimization and prompt-decoupled ratio estimation rather than encoder width; retaining the single section-guided spatial branch provides consistent development-set gains across every seed, interpretable torso attention localization in Fig.~\ref{fig:heatmap}, and visibility-aware crop-edge shrinkage without the parameter overhead of dual-branch fusion or the non-significant $0.12$~mm Strip2D bottleneck.

\begin{table}[!t]
\centering
\caption{Controlled Image-Swap and Fixed-$\bm{\beta}_0$ Local Proportion ($\Delta\mathbf{r}$) Audit Across Six Benchmarks ($\mathrm{Girth\text{-}3}$ MAE in mm)}
\label{tab:swap}
\scriptsize
\setlength{\tabcolsep}{0pt}
\begin{tabular*}{\columnwidth}{@{\extracolsep{\fill}}lcccccc}
\toprule
 & \multicolumn{4}{c}{Full-Image Swap (Subject-Mean)} & \multicolumn{2}{c}{Fixed-$\bm{\beta}_0$ $\Delta\mathbf{r}$ Audit} \\
\cmidrule(lr){2-5} \cmidrule(lr){6-7}
Cohort ($N$) & MLP & \textbf{Own} & NN & Rand. & w/o $\Delta\mathbf{r}$ & Own / NN$_{\Delta\mathbf{r}}$ \\
\midrule
AGORA (300) & \textbf{14.13} & 15.07$^*$ & 16.16 & 31.44 & 24.55 & \textbf{19.13}$^\S$ / 19.86 \\
BEDLAM (200) & 39.21 & \textbf{34.78}$^*$ & 36.64 & 54.70 & 41.05 & \textbf{37.69} / 37.91 \\
HuMMan (37) & 19.86 & \textbf{16.58} & 16.90 & 17.50 & 25.52 & \textbf{19.74} / 19.99 \\
3DPW (5) & 25.54 & \textbf{15.19} & 16.24 & 17.58 & \textbf{17.76} & 19.25 / 18.23 \\
HBW-Val (10) & 48.21 & \textbf{36.62} & 41.81 & 45.31 & 40.35 & \textbf{37.73} / 39.10 \\
RealBody (24) & 48.58 & \textbf{43.30} & 44.10 & 48.09 & \textbf{44.13} & 44.14 / 44.68 \\
\midrule
\textbf{Avg6 (Macro)} & 32.59 & \textbf{26.92}$^*$ & 28.64 & 35.77 & 32.22 & \textbf{29.61} / 29.96 \\
\bottomrule
\end{tabular*}
\par\vspace{2pt}{\footnotesize Left: five-draw ten-seed single-model subject-mean full-image swap replacing $(\bm{\beta}_0,\mathbf{T}_{\mathrm{sh}},\mathbf{F}_{\mathrm{raw}},\mathbf{p}_{\mathrm{cam}})$ with the nearest-$\{H,W\}$ neighbor (\texttt{NN}) or a random subject; $^*$95\% CI of \texttt{Own}$-$\texttt{NN} excludes zero (macro $-1.72\;[-3.14,-0.40]$~mm; AGORA $-1.08\;[-1.97,-0.23]$~mm; BEDLAM $-1.86\;[-3.58,-0.13]$~mm). Right: ten-seed per-view protocol holding $\{H,W\}$, $\bm{\beta}_0$, visual scale, regional uncertainties, gate multipliers, and solver fixed while varying only $\Delta\mathbf{r}$; macro \texttt{Own}$-$\texttt{w/o $\Delta\mathbf{r}$} is $-2.61\;[-3.16,-2.08]$~mm, macro \texttt{Own}$-$\texttt{NN$_{\Delta\mathbf{r}}$} is $-0.35\;[-0.86,+0.12]$~mm, and $^\S$AGORA \texttt{Own}$-$\texttt{NN$_{\Delta\mathbf{r}}$} is $-0.73\;[-1.09,-0.37]$~mm.}
\end{table}

\begin{figure*}[!t]
    \centering
    \includegraphics[width=0.95\textwidth]{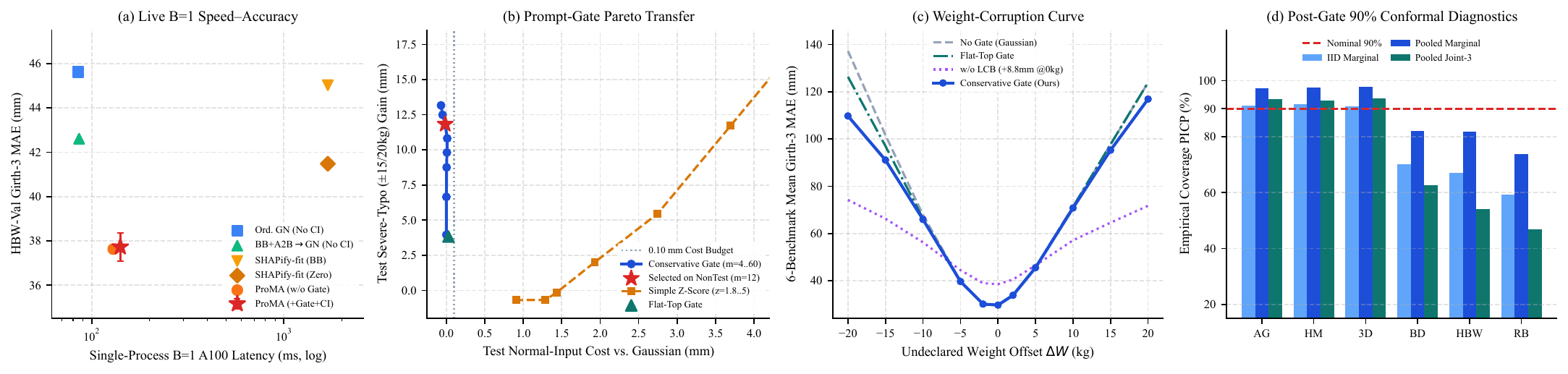}
    \caption{Single-process runtime, prompt-gate Pareto transfer, weight-corruption curves, and post-gate conformal diagnostics. (a) Uncontended single-process $B=1$ NVIDIA A100 latency across $10$ warm-ups and $50$ repeats vs.\ HBW-Val $\mathrm{Girth\text{-}3}$ MAE. (b) Exact-solver six-benchmark test Pareto frontier of severe-typo error reduction vs.\ normal-input cost comparing our Conservative Gate against Simple Z-Score and Flat-Top rules. (c) Eleven-point undeclared weight-offset curve across $\Delta W \in [-20, +20]$~kg. (d) Post-gate nominal $90\%$ split-conformal coverage across same-domain marginal, multi-corpus marginal, and multi-corpus joint three-girth metrics.}
    \label{fig:fim}
\end{figure*}

\subsection{Visual Proportions Beyond Height and Weight}
\label{subsec:visual_value}

To determine where and how visual features improve upon height and weight, Table~\ref{tab:swap}, Fig.~\ref{fig:pareto}(b)--(c), and Fig.~\ref{fig:pnp}(b) combine regional attribution, full-image swapping, and fixed-$\bm{\beta}_0$ local-proportion interventions.

\emph{1) Hip-Concentrated Gain and Local Residual Decomposition:} Decomposing ProMA's per-subject gain over Same-Corpus $\{H,W\}$ MLP in Fig.~\ref{fig:pnp}(b) reveals small chest and waist shifts of $1.66$ and $1.03$~mm whose $95\%$ CIs cross zero, whereas hip error drops by $11.54$~mm with $95\%$ CI $[-15.41, -7.78]$~mm, accounting for $81.1\%$ of visual improvement and reaching $24.93$~mm on HBW-Val. Holding $\{H,W\}$ prompts, initial shape $\bm{\beta}_0$, visual scale, uncertainties, gate multipliers, and solver fixed in Table~\ref{tab:swap} shows that Stage~A's ratio residual $\Delta\mathbf{r}$ lowers six-benchmark per-view $\mathrm{Avg6}$ by $2.61$~mm with hierarchical 95\% CI $[-3.16, -2.08]$~mm, reducing error by $2.62$--$5.78$~mm across HBW-Val, BEDLAM, AGORA, and HuMMan. Nearest-$\{H,W\}$ $\Delta\mathbf{r}$ swaps decompose this $2.61$~mm gain into $2.26$~mm with CI $[-2.83, -1.69]$~mm of shared cohort- and somatotype-level calibration and $0.35$~mm with CI $[-0.86, +0.12]$~mm of within-$\{H,W\}$ individual discrimination. Across individual cohorts, this person-specific effect reaches $-0.73$~mm with CI $[-1.09, -0.37]$~mm on AGORA and $-1.37$~mm with CI $[-3.69, +0.60]$~mm on HBW-Val, where nearest-neighbor $\Delta\mathbf{r}$ replacement raises subject-mean hip error from $30.12$ to $33.73$~mm. Swapping $\Delta\mathbf{r}$ alone also drops matched-$\{H,W\}$ pairwise hip ordering accuracy from $69.8\%$ to $59.8\%$ on AGORA and from $58.6\%$ to $52.2\%$ on BEDLAM. On five-actor 3DPW, single-frame motion blur adds $1.02$~mm per-frame $\Delta\mathbf{r}$ swap noise, while multi-frame averaging recovers a $1.19$~mm subject-mean gain over zeroing $\Delta\mathbf{r}$.

\emph{2) Single-Photo Boundary on Casual Smartphone Captures:} Under full-image swapping in the left block of Table~\ref{tab:swap}, replacing a subject's image with a nearest-$\{H,W\}$ neighbor raises ten-seed subject-mean macro error from $26.92$ to $28.64$~mm, a significant paired increase of $+1.72$~mm with 95\% CI $[+0.40, +3.14]$~mm driven by $+1.08$~mm on AGORA, $+1.86$~mm on BEDLAM, and $+5.19$~mm on HBW-Val. On RealBody-24, own images outperform random-image swaps at $43.30$ versus $48.09$~mm through global posture and framing alignment, yet remain close to nearest-$\{H,W\}$ image swaps at $44.10$~mm and zeroed $\Delta\mathbf{r}$ at $44.14$ versus $44.13$~mm per view. Uncalibrated single front and side smartphone photographs under everyday clothing thus provide limited within-$\{H,W\}$ individual contour separation.

\subsection{Robustness to Missing, Noisy, and Corrupted Prompts}
\label{subsec:generalization}

\emph{Prompt Subsets and Self-Report Noise:} Without retraining, a single ProMA model handles missing or supplemental prompts continuously through $g_{\mathrm{any}}(\bm{\tau})$ in Supplementary Table~XI, lowering macro $\mathrm{Avg6}$ from $90.39$~mm unprompted to $66.23$~mm with $\{H\}$, $32.80$~mm with $\{W\}$, $29.61$~mm with $\{H,W\}$, and $23.36$~mm with $\{H,W,\text{Waist}\}$. Partial single-cue prompts show two expected physical asymmetries: without mass, stature-only $\{H\}$ leaves BEDLAM and HBW nearly unchanged and raises 3DPW error from $46.38$ to $59.96$~mm, whereas on manual-tape RealBody-24 weight-only $\{W\}$ reaches $42.00$~mm compared with $44.14$~mm for $\{H,W\}$ because flexible visual stature absorbs part of the convex-hull-to-tape chest and waist offset. Across the five sex-labeled cohorts, supplying sex lowers five-cohort macro error to $30.22$~mm ahead of $32.20$~mm for CAESAR A2B and $31.61$~mm for Backbone+A2B $\to$ GN. Once sex is explicitly provided, visual gender inference is no longer required and ProMA tracks CAESAR A2B closely on BEDLAM-OOD at $35.96$ versus $35.56$~mm and on HBW-Val at $33.32$ versus $33.55$~mm while trailing Backbone+A2B $\to$ GN by $0.93$~mm on RealBody-24; implicit sex inference therefore accounts for much of the hip-dominated visual advantage under unsexed $\{H, W\}$ inputs, while remaining within-sex variation under outerwear approaches the physical dispersion ceiling analyzed in Section~\ref{sec:discussion}. Sweeping undeclared weight noise $\sigma_W \in \{2, 5, 8\}$~kg and physiological Siri body-density spread $\sigma_\rho = 0.035$~kg/L preserves $4.4$--$5.2$~mm five-cohort margins over Backbone+A2B $\to$ GN and $\{H,W\}$ MLP; at $\sigma_W = 8$~kg, Gaussian tail draws raise gate intervention to $1.95\%$ and reduce error from $48.46$ to $47.36$~mm.

\begin{table*}[!t]
\centering
\caption{Eleven-Point Prompt-Corruption Stress Curve (Six-Benchmark Mean $\mathrm{Girth\text{-}3}$ MAE in mm), Exact-Solver Development-to-Test Pareto Transfer, and Single-Process Uncontended $B=1$ NVIDIA A100 Latency ($10$ Warm-Ups, $50$ Repeats)}
\label{tab:robust_lat}
\scriptsize
\setlength{\tabcolsep}{0pt}
\begin{tabular*}{\textwidth}{@{\extracolsep{\fill}}lccccccccccc}
\toprule
Low-Clean-Cost Gate Strategy (5 Seeds) & $-20$~kg & $-15$~kg & $-10$~kg & $-5$~kg & $-2$~kg & $0$~kg & $+2$~kg & $+5$~kg & $+10$~kg & $+15$~kg & $+20$~kg \\
\midrule
No Gate (Baseline Gaussian Fusion) & 137.28 & 101.64 & 67.86 & 39.74 & \textbf{30.09} & 29.68 & 33.87 & 45.60 & 71.27 & 97.72 & 123.92 \\
Flat-Top Cauchy Gate & 126.36 & 97.00 & 66.35 & \textbf{39.53} & 30.10 & 29.72 & 33.90 & 45.62 & 71.28 & 97.73 & 123.92 \\
Simple Z-Score Rule ($z{=}4.0$) & 136.94 & 102.32 & 68.76 & 40.80 & 31.27 & 30.94 & 35.19 & 46.95 & 72.55 & 99.17 & 124.83 \\
\textbf{ProMA Conservative Gate (Ours)} & \textbf{109.75} & \textbf{91.08} & \textbf{65.94} & 39.67 & 30.10 & \textbf{29.67} & \textbf{33.84} & \textbf{45.52} & \textbf{70.80} & \textbf{95.28} & \textbf{116.91} \\
\midrule
\emph{Diagnostic Ablation: w/o LCB ($70.4\%$ clean trig.)} & \emph{74.19} & \emph{66.26} & \emph{56.25} & \emph{44.48} & \emph{38.95} & \emph{38.50} & \emph{40.52} & \emph{46.52} & \emph{57.11} & \emph{64.58} & \emph{71.72} \\
\midrule
Exact-Solver Pareto Transfer (5 Seeds) & \multicolumn{2}{c}{Dev.\ Clean Cost} & \multicolumn{2}{c}{Dev.\ Severe Gain} & \multicolumn{2}{c}{Test Clean Cost} & \multicolumn{2}{c}{Test Severe Gain} & \multicolumn{3}{c}{Test Clean Intervene Rate} \\
\midrule
\textbf{Conservative $m{=}12$ (Selected, $u_{\min}{=}2.0$)} & \multicolumn{2}{c}{$0.038$~mm} & \multicolumn{2}{c}{$14.82$~mm} & \multicolumn{2}{c}{$\mathbf{-0.015}$~mm} & \multicolumn{2}{c}{$\mathbf{11.83}$~mm} & \multicolumn{3}{c}{$0.25\%$ (RealBody: $0.83\%$)} \\
Conservative $m{=}4$ / $m{=}24$ & \multicolumn{2}{c}{$0.060 / 0.026$~mm} & \multicolumn{2}{c}{$16.40 / 12.40$~mm} & \multicolumn{2}{c}{$-0.069 / +0.008$~mm} & \multicolumn{2}{c}{$13.16 / 9.81$~mm} & \multicolumn{3}{c}{$0.46\% / 0.06\%$} \\
Simple Z-Score $z{=}4.0$ / $z{=}2.2$ & \multicolumn{2}{c}{$0.032 / 1.264$~mm} & \multicolumn{2}{c}{$0.29 / 16.55$~mm} & \multicolumn{2}{c}{$+1.287 / +3.697$~mm} & \multicolumn{2}{c}{$-0.68 / 11.73$~mm} & \multicolumn{3}{c}{$0.95\% / 6.25\%$} \\
Flat-Top / w/o LCB (Risk-Argmin) & \multicolumn{2}{c}{$0.083 / 8.256$~mm} & \multicolumn{2}{c}{$4.53 / 58.10$~mm} & \multicolumn{2}{c}{$+0.028 / +8.521$~mm} & \multicolumn{2}{c}{$3.83 / 45.91$~mm} & \multicolumn{3}{c}{$0.00\% / 70.43\%$} \\
\midrule
Single-Process $B{=}1$ Runtime & \multicolumn{3}{c}{Trainable Head Parameters} & \multicolumn{3}{c}{Median [P90] Latency (ms)} & \multicolumn{2}{c}{Speedup vs.\ Fit} & \multicolumn{3}{c}{HBW-Val $\mathrm{Girth\text{-}3}$ MAE (mm)} \\
\midrule
Frozen SMPLest-X-H Backbone & \multicolumn{3}{c}{$0$ ($632\mathrm{M}$ Frozen ViT-H)} & \multicolumn{3}{c}{$35.25$ [$35.47$]} & \multicolumn{2}{c}{--} & \multicolumn{3}{c}{$81.44$} \\
Ordinary 10D GN / Backbone+A2B $\to$ GN & \multicolumn{3}{c}{$0$ (Zero-Training Solver)} & \multicolumn{3}{c}{$84.73$ [$88.52$] / $85.97$ [$90.04$]} & \multicolumn{2}{c}{$20.0\times / 19.7\times$} & \multicolumn{3}{c}{$45.62 / 42.61$} \\
\textbf{ProMA w/o Gate / Full (+Gate+CI)} & \multicolumn{3}{c}{\textbf{1.00M} / \textbf{1.05M} ($+51.6\mathrm{K}$ Gate)} & \multicolumn{3}{c}{$\mathbf{129.51}$ [$137.55$] / $\mathbf{140.89}$ [$147.78$]} & \multicolumn{2}{c}{$\mathbf{13.1\times / 12.0\times}$} & \multicolumn{3}{c}{$\mathbf{37.63 / 37.73}$} \\
SHAPify-Style 100-Iter Fit (No KP) & \multicolumn{3}{c}{$0$ (+External OpenPose-25)} & \multicolumn{3}{c}{$1{,}692.91$ [$1{,}699.50$]} & \multicolumn{2}{c}{$1.0\times$} & \multicolumn{3}{c}{$45.02$ (BB) / $41.48$ (Zero)} \\
\bottomrule
\end{tabular*}
\par\vspace{2pt}{\footnotesize Top and middle blocks evaluate the first five sealed seeds ($2027$--$2031$); boldface marks the lowest error among deployable gates satisfying $<1$~mm normal-input cost, while the italicized diagnostic row omits lower-confidence-bound penalization, degrading $0$~kg accuracy by $+8.82$~mm. Across all ten seeds, $m{=}12$ development clean cost is $0.054$~mm, EB-shrunk ungated vs.\ gated macro $\mathrm{Avg6}$ at $0$~kg is $29.596$ vs.\ $29.612$~mm ($+0.016$~mm, vs.\ $29.635$~mm raw point ProMA in Table~\ref{tab:ablation}), and RealBody-24 normal trigger rate is $1.46\%$. Latencies measure single-crop inference in one uncontended process on an NVIDIA A100-PCIE-40GB GPU excluding upstream person/OpenPose detection ($3$ warm-ups, $20$ repeats for 100-step SHAPify).}
\end{table*}

\emph{Fail-Safe Weight-Corruption Transfer:} Table~\ref{tab:robust_lat} and Fig.~\ref{fig:fim}(b)--(c) evaluate undeclared weight offsets from $-20$ to $+20$~kg over the first five sealed seeds, with all ten seeds verified at $0$~kg. Because bulky outerwear and under-reported mass overlap in volume-residual space, omitting lower-confidence-bound penalization cuts $\pm 20$~kg error to $71.7$--$74.2$~mm only by misfiring on $70.4\%$ of clean inputs and degrading $0$~kg accuracy by $+8.82$~mm. Simple Z-score thresholding at $z=4.0$ tuned on development data likewise fails under domain shift, adding $+1.29$~mm clean penalty with $-0.68$~mm severe-typo gain. Operating instead as a zero-harm-first fail-safe guard, our Conservative Counterfactual Gate remains deliberately inactive across moderate $\pm 2$--$10$~kg noise while leading all low-clean-cost rules on $9$ of $11$ offset levels: it transfers from $0.054$~mm development clean cost to $+0.016$~mm ten-seed test clean cost yet cuts $-20$~kg error by $27.53$~mm overall and $40.71$~mm on RealBody-24, $-15$~kg error by $10.56$~mm, and $+20$~kg error by $7.01$~mm where one-sided Flat-Top provides no protection.

\begin{table}[!t]
\centering
\caption{Post-Gate Nominal 90\% Split-Conformal Diagnostics and RealBody-24 Tape-Protocol Offset Calibration (mm)}
\label{tab:conformal}
\scriptsize
\setlength{\tabcolsep}{0pt}
\begin{tabular*}{\columnwidth}{@{\extracolsep{\fill}}lcccccc}
\toprule
 & \multicolumn{3}{c}{Same-Domain Bank} & \multicolumn{3}{c}{Multi-Corpus Bank} \\
\cmidrule(lr){2-4} \cmidrule(lr){5-7}
Benchmark ($N$) & Marg.\% & Joint3\% & MPIW & Marg.\% & Joint3\% & MPIW \\
\midrule
AGORA-300 (300) & 91.15\% & 79.99\% & 85.1 & 97.32\% & 93.46\% & 117.6 \\
HuMMan-37 (37) & 91.51\% & 80.02\% & 91.0 & 97.65\% & 93.00\% & 125.6 \\
3DPW-Test (5) & 90.82\% & 75.93\% & 86.8 & 97.80\% & 93.56\% & 119.8 \\
BEDLAM-OOD (200) & 70.08\% & 44.00\% & 86.6 & 82.01\% & 62.63\% & 119.5 \\
HBW-Val (10) & 67.03\% & 30.73\% & 85.9 & 81.75\% & 54.16\% & 118.4 \\
RealBody-24 (24) & 59.29\% & 21.33\% & 87.7 & 73.71\% & 46.92\% & 121.1 \\
\midrule
\multicolumn{7}{l}{\emph{RealBody-24 Tape-Protocol Offset Calibration ($N{=}24$, Subject-Mean)}} \\
Method & Raw & LOOCV $\downarrow$ & Hip $\rho$ & $k{=}3$ Cal. & $k{=}5$ Cal. & $k{=}10$ Cal. \\
\midrule
Same-Corpus $\{H,W\}$ MLP & 48.54 & 47.23 & 0.690 & 55.26 & 51.91 & 48.84 \\
CAESAR-Poly A2B & 47.89 & 42.14 & 0.831 & 49.08 & 45.88 & 43.33 \\
Ordinary 10D GN & 46.73 & 41.49 & 0.831 & 48.91 & 45.69 & 42.95 \\
Backbone+A2B $\to$ GN & 43.83 & 41.38 & 0.836 & 48.50 & 45.23 & 42.47 \\
\textbf{ProMA (Ours)} & \textbf{42.68} & \textbf{37.00} & \textbf{0.906} & \textbf{43.38} & \textbf{40.61} & \textbf{38.24} \\
\bottomrule
\end{tabular*}
\par\vspace{2pt}{\footnotesize Top: \texttt{Same-Domain Bank} uses $266$ AGORA hold-out subjects; \texttt{Marg.\%} and \texttt{Joint3\%} denote per-girth mean and simultaneous three-girth coverage; \texttt{MPIW} is mean interval width in mm. Bottom: exploratory two-view ten-seed ensemble subject-mean diagnostic fitting a constant 3-girth offset on calibration subjects and subtracting it on disjoint test subjects across $4{,}000$ random splits; ProMA ranks lowest among all five six-benchmark external baselines in $91.4\%$, $94.9\%$, and $95.2\%$ of splits at $k{=}3, 5, 10$.}
\end{table}

\subsection{Conformal Credibility, Protocol Calibration, Runtime, and Qualitative Results}
\label{subsec:qual}

\emph{Post-Gate Conformal Diagnostics and Tape-Protocol Calibration:} Table~\ref{tab:conformal} and Fig.~\ref{fig:fim}(d) pair nominal $90\%$ split-conformal coverage with RealBody-24 protocol-offset diagnostics. On AGORA-300, HuMMan-37, and 3DPW-Test, the same-domain bank tracks the $90\%$ marginal target closely at $90.82\%$--$91.51\%$ with $85.1$--$91.0$~mm width, whereas the wider $117.6$--$125.6$~mm multi-corpus bank reaches roughly $93\%$ simultaneous three-girth coverage. Under close-up and smartphone shifts on BEDLAM-OOD, HBW-Val, and RealBody-24, multi-corpus marginal coverage drops to $82.01\%$, $81.75\%$, and $73.71\%$, functioning as an operational shift detector rather than an uncalibrated out-of-distribution guarantee. Signed error decomposition on RealBody-24 directly explains both this coverage drop and the raw tie with Backbone+A2B $\to$ GN: every 3D-scan-trained method overestimates snug manual tailor tape by $+23$ to $+28$~mm on chest and $+29$ to $+42$~mm on waist while ProMA underestimates hips by $-19.7$~mm. Subtracting a constant three-girth offset fitted strictly on disjoint subjects via leave-one-subject-out cross-validation lowers ProMA's subject-mean error from $42.68$ to $37.00$~mm with the highest hip Spearman rank correlation of $0.906$, outperforming all five six-benchmark external baselines by $4.33$--$10.23$~mm. Estimating that offset from $k=5$ randomly sampled tape-measured users yields $40.61$~mm versus $45.23$~mm for Backbone+A2B $\to$ GN and ranks ProMA lowest among all six methods in $94.9\%$ of $4{,}000$ random splits. At $N=24$, four of five LOOCV margins satisfy unadjusted $p < 0.05$ with $p = 0.084$ against Backbone+A2B $\to$ GN, and the $-10.23$~mm lead over $\{H,W\}$ MLP survives five-test Holm adjustment at $p_{\mathrm{Holm}} = 0.0045$. Post-LOOCV image swapping remains flat at $38.28$ versus $37.65$~mm, showing that calibrated RealBody-24 gains stem from $\{H,W\}$-conditioned priors and cohort-level visual posture alignment.

\begin{figure*}[!t]
    \centering
    \includegraphics[width=0.83\textwidth]{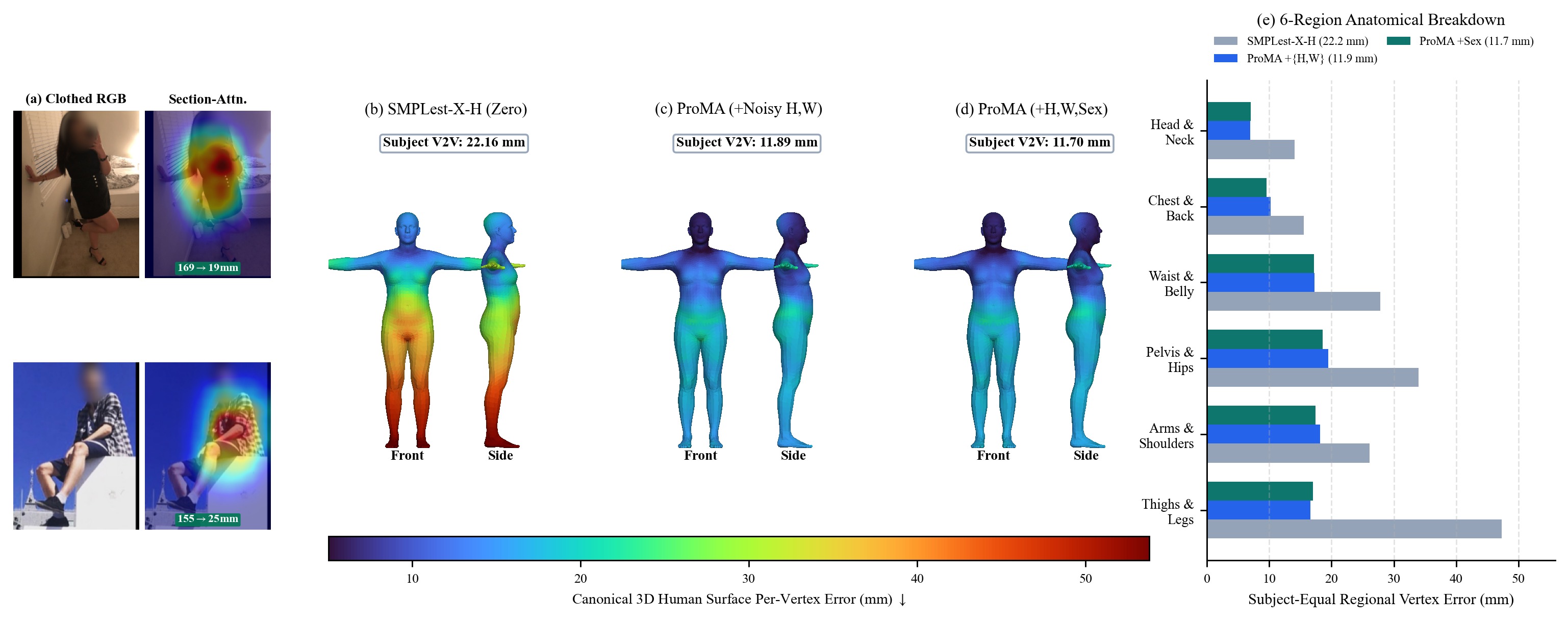}
    \caption{Section-guided 2D torso cross-attention and canonical 10,475-vertex 3D surface error anatomy of ProMA on HBW-Val. (a) Face-blurred $256\times 192$ crops overlaid with mean chest, waist, and hip query attention maps focused onto torso cross-sections by (\ref{eq:section_bias}). (b)--(d) Smooth Lambertian front and side 3D surface error meshes showing a $46.3\%$--$47.2\%$ canonical vertex error reduction from $22.16$~mm to $11.89$ and $11.70$~mm over SMPLest-X-H. (e) Six-region vertex breakdown.}
    \label{fig:heatmap}
\end{figure*}

\begin{figure*}[!t]
    \centering
    \includegraphics[width=0.79\textwidth]{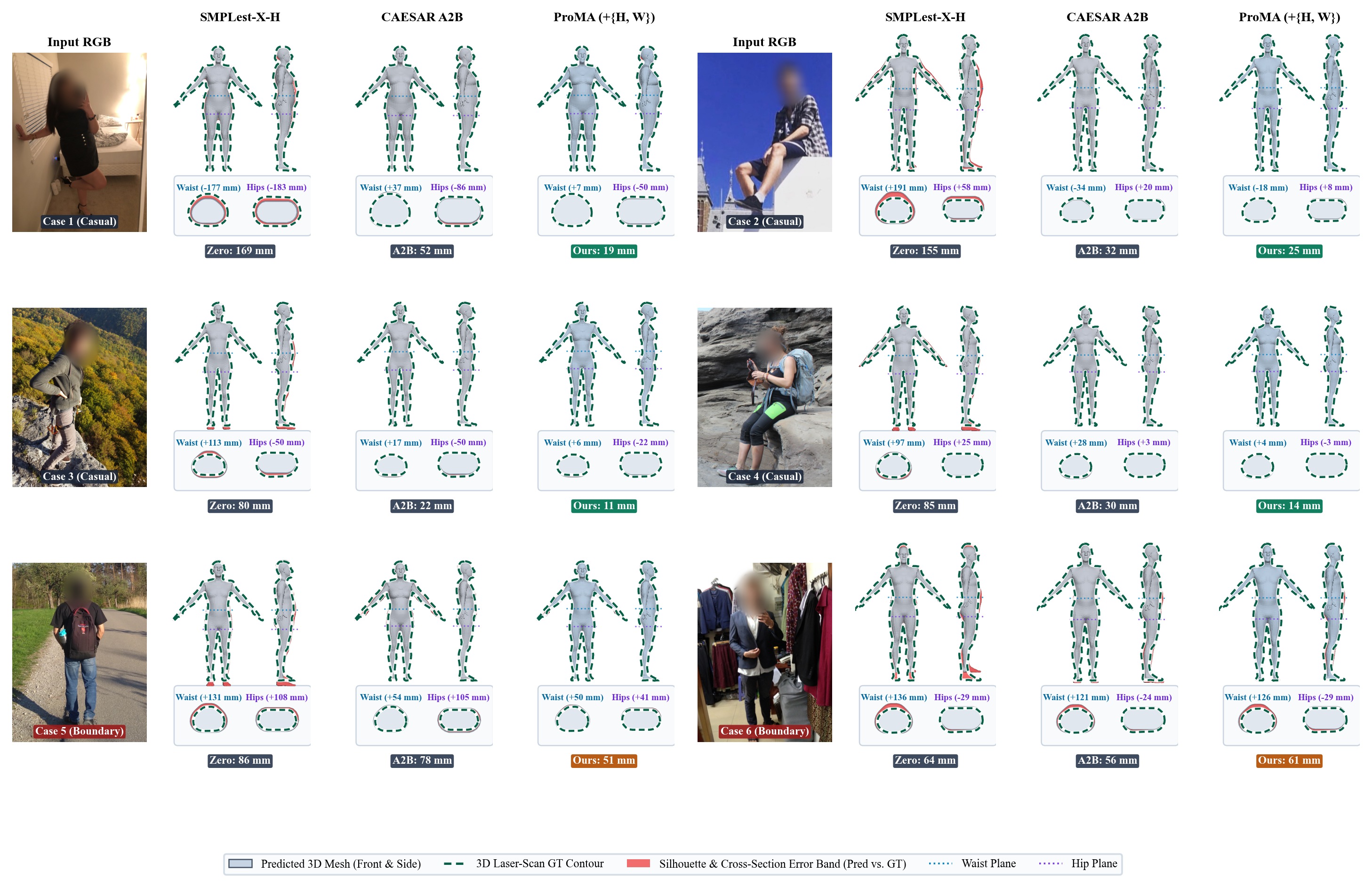}
    \caption{Qualitative 3D reconstructions and magnified top-down waist and hip cross-section slices on face-blurred HBW-Val photographs under noisy $\{H, W\}$ prompts. Rows 1--2 show casual indoor and outdoor clothing; row 3 displays the two highest-error boundary cases involving rear backpack occlusion and a structured suit jacket. Coral-red regions mark silhouette and cross-section discrepancies against dashed dark-green 3D laser-scan contours.}
    \label{fig:qual}
\end{figure*}

\emph{End-to-End Runtime and Qualitative Visualizations:} Timed in one uncontended $B=1$ process on an NVIDIA A100-PCIE-40GB GPU in Table~\ref{tab:robust_lat} and Fig.~\ref{fig:fim}(a), frozen SMPLest-X-H takes $35.3$~ms, Stage~A plus iterative 10,475-vertex mesh-slice and volume Gauss--Newton updates add $94.3$~ms for $129.5$~ms point ProMA, and the five-fold gate plus Laplace conformal covariance add $11.4$~ms for $140.9$~ms end-to-end, running $12.0\times$ faster than 100-step SHAPify-style fitting at $1{,}692.9$~ms excluding OpenPose. Fig.~\ref{fig:heatmap} shows projected 384-vertex section biases concentrating query attention onto the torso while suppressing background clutter on HBW-Val, lowering canonical vertex error from $22.16$ to $11.89$~mm under $\{H,W\}$ and pelvis-and-hip error from $33.94$ to $19.49$~mm. Fig.~\ref{fig:qual} compares front and side meshes against laser-scan contours across six HBW subjects, cutting error by $69$--$150$~mm over SMPLest-X-H and $7$--$33$~mm over CAESAR A2B across casual outfits in rows 1--2 while showing residual failures under backpack occlusion at $51$~mm and structured suit jackets at $61$~mm in row 3.

\section{Discussion and Limitations}
\label{sec:discussion}

\emph{Visual Identifiability and Anthropometric Dispersion:} Across $2{,}505$ real subjects scanned by commercial Treedy photogrammetry in Amazon BodyM~\cite{ruiz2022bodym}, $38{,}990$ pairs matched within $2$~cm in stature and $2$~kg in mass still differ by $40.55$~mm in mean three-girth circumference, narrowing only to $37.82$~mm within the same biological sex. A quadratic $\{H,W\}$ regressor fitted on $2{,}018$ BodyM scans achieves $29.4$--$29.6$~mm within the scanner protocol in Supplementary Table~XII, yet incurs $49.53$~mm error with a $+30.1$~mm systematic offset on manual-tape RealBody-24, compared with $44.14$~mm per view for ProMA and $37.00$~mm after two-view leave-one-out calibration. Together with our swap audits and sex-conditioned comparisons, these results delineate where single-photo cues carry metric information: under unsexed $\{H,W\}$ prompts, appearance provides strong dimorphic sex inference and somatotype calibration concentrated at the hips, whereas once user sex is supplied, residual individual contour variance under loose outerwear approaches the physical occlusion ceiling on casual smartphone photographs.

\emph{Protocol Mismatch and Operational Diagnostics:} The systematic discrepancy between 3D-scan convex-hull perimeters and snug tailor-tape measurements drives both the uncalibrated RealBody-24 tie and the drop in pooled conformal coverage to $73.7\%$ marginal and $46.9\%$ joint three-girth accuracy across $118$--$126$~mm intervals. Viewing post-gate split-conformal coverage as a deployment monitor surfaces such protocol shifts directly, after which fitting a three-girth offset on $k=5$ tape-measured users recovers a clear lead over external baselines. Similarly, deploying the counterfactual prompt gate as a conservative fail-safe guard reflects an intrinsic physical overlap between garment inflation and under-reported mass, prioritizing near-zero normal-input cost over aggressive correction at $\pm 15$--$20$~kg and yielding partial error recovery at a $1.46\%$ normal trigger rate on RealBody-24.

\emph{Limitations and Future Work:} RealBody-24 remains the sole public cohort combining scale weights, manual tailor-tape girths, and smartphone photos, yet $N=24$ limits statistical power and its uncalibrated $44.14$~mm per-view error approaches one $40$--$60$~mm garment grade. Larger multi-view studies recording both self-reported and scale weights are needed to test within-sex contour discrimination and BMI-correlated density shifts beyond zero-mean Siri dispersion. Methodologically, optimizing 10D neutral SMPL-X for torso convex-hull girths trades $0.4$--$1.9$~mm of $\mathrm{P2P}_{20\mathrm{K}}$ surface error on AGORA, HuMMan, and HBW; extending this implicit measurement-space solver to gendered or higher-dimensional shape bases, multi-view fusion, garment-thickness priors, and protocol-adaptive conformal calibration is a direct avenue for future work.

\section{Conclusion}
\label{sec:conclusion}

We introduced ProMA, a feed-forward measurement-space optimization framework that reconciles a single clothed photograph with uncertain numeric biometric prompts on one 10D neutral SMPL-X mesh. Coupling an analytical Cauchy convex-hull operator and Danskin subgradients to a four-step damped Gauss--Newton layer trained via approximate implicit differentiation eliminates the cross-domain scale drift of direct neural regressors while running $12.0\times$ faster than keypoint fitting at $140.9$~ms per image. Across six public clothed benchmarks totaling $576$ subjects, ProMA reaches $29.61$~mm macro-average and $26.98$~mm subject-weighted error on SMPLest-X-H, transfers cleanly to SMPLer-X-H32 at $29.71$~mm, and pairs fail-safe gating with post-gate conformal shift diagnostics. Together with our swap, sex-conditioned, and protocol-calibration audits, these findings delineate clear empirical boundaries for single-photo clothed anthropometry and establish a reproducible baseline for practical non-contact sizing.

\section*{Ethics and Data Use}
We used only existing datasets and did not recruit or contact participants or collect new measurements. Because this study was a secondary analysis of existing records with no participant interaction, we did not seek separate ethics review or obtain new informed consent. RealBody-24 provided measured weights and tape measurements. We simulated noisy biometric prompts from reference geometry for the other five cohorts.

\section*{Acknowledgment}
The authors thank the maintainers of SMPL-X, SMPLest-X, SMPLer-X, SHAPY/HBW, AGORA, BEDLAM, HuMMan, 3DPW, BodyM, UniqueData, and UD-Biometrics for making their models and datasets available for academic research.

\bibliographystyle{IEEEtran}
\bibliography{references}

\begin{thebibliography}{10}
\providecommand{\url}[1]{#1}
\csname url@samestyle\endcsname
\providecommand{\newblock}{\relax}
\providecommand{\bibinfo}[2]{#2}
\providecommand{\BIBentrySTDinterwordspacing}{\spaceskip=0pt\relax}
\providecommand{\BIBentryALTinterwordstretchfactor}{4}
\providecommand{\BIBentryALTinterwordspacing}{\spaceskip=\fontdimen2\font plus
\BIBentryALTinterwordstretchfactor\fontdimen3\font minus
  \fontdimen4\font\relax}
\providecommand{\BIBforeignlanguage}[2]{{%
\expandafter\ifx\csname l@#1\endcsname\relax
\typeout{** WARNING: IEEEtran.bst: No hyphenation pattern has been}%
\typeout{** loaded for the language `#1'. Using the pattern for}%
\typeout{** the default language instead.}%
\else
\language=\csname l@#1\endcsname
\fi
#2}}
\providecommand{\BIBdecl}{\relax}
\BIBdecl

\bibitem{loper2015smpl}
M.~Loper \emph{et~al.}, ``{SMPL}: A skinned multi-person linear model,''
  \emph{ACM Trans. Graph.}, vol.~34, no.~6, pp. 248:1--248:16, 2015.

\bibitem{pavlakos2019smplx}
G.~Pavlakos \emph{et~al.}, ``Expressive body capture: {3D} hands, face, and
  body from a single image,'' in \emph{Proc. IEEE/CVF Conf. Comput. Vis.
  Pattern Recognit. (CVPR)}, 2019, pp. 10\,975--10\,985.

\bibitem{choutas2022shapy}
V.~Choutas \emph{et~al.}, ``Accurate {3D} body shape regression using metric
  and semantic attributes,'' in \emph{Proc. IEEE/CVF Conf. Comput. Vis. Pattern
  Recognit. (CVPR)}, 2022, pp. 2718--2728.

\bibitem{pujades2019virtualcaliper}
S.~Pujades \emph{et~al.}, ``The virtual caliper: Rapid creation of metrically
  accurate avatars from {3D} measurements,'' \emph{IEEE Trans. Vis. Comput.
  Graph.}, vol.~25, no.~5, pp. 1887--1897, 2019.

\bibitem{chen2025focused}
S.~Chen \emph{et~al.}, ``A focused human body model for accurate anthropometric
  measurements extraction,'' in \emph{Proc. IEEE/CVF Conf. Comput. Vis. Pattern
  Recognit. (CVPR)}, 2025, pp. 22\,658--22\,667.

\bibitem{kanazawa2018hmr}
A.~Kanazawa \emph{et~al.}, ``End-to-end recovery of human shape and pose,'' in
  \emph{Proc. IEEE/CVF Conf. Comput. Vis. Pattern Recognit. (CVPR)}, 2018, pp.
  7122--7131.

\bibitem{li2022cliff}
Z.~Li \emph{et~al.}, ``{CLIFF}: Carrying location information in full frames
  into human pose and shape estimation,'' in \emph{Proc. Eur. Conf. Comput.
  Vis. (ECCV)}, 2022, pp. 590--606.

\bibitem{goel2023hmr2}
S.~Goel \emph{et~al.}, ``Humans in {4D}: Reconstructing and tracking humans
  with transformers,'' in \emph{Proc. IEEE/CVF Int. Conf. Comput. Vis. (ICCV)},
  2023, pp. 14\,783--14\,794.

\bibitem{yin2025smplestx}
W.~Yin \emph{et~al.}, ``{SMPLest-X}: Ultimate scaling for expressive human pose
  and shape estimation,'' \emph{IEEE Trans. Pattern Anal. Mach. Intell.},
  vol.~48, no.~2, pp. 1778--1794, Feb. 2026.

\bibitem{li2025hyre}
W.~Li \emph{et~al.}, ``{HYRE}: Hybrid regressor for {3D} human pose and shape
  estimation,'' \emph{IEEE Trans. Image Process.}, vol.~34, pp. 235--246, 2025.

\bibitem{connor2007selfreport}
S.~Connor~Gorber \emph{et~al.}, ``A comparison of direct vs. self-report
  measures for assessing height, weight and body mass index: A systematic
  review,'' \emph{Obesity Reviews}, vol.~8, no.~4, pp. 307--326, 2007.

\bibitem{bian2024shapeboost}
S.~Bian \emph{et~al.}, ``{ShapeBoost}: Boosting human shape estimation with
  part-based parameterization and clothing-preserving augmentation,'' in
  \emph{Proc. AAAI Conf. Artif. Intell.}, vol.~38, no.~2, 2024, pp. 828--836.

\bibitem{patel2025camerahmr}
P.~Patel and M.~J. Black, ``{CameraHMR}: Aligning people with perspective,'' in
  \emph{Proc. Int. Conf. 3D Vis. (3DV)}, 2025, pp. 1562--1571.

\bibitem{wang2025prompthmr}
Y.~Wang \emph{et~al.}, ``{PromptHMR}: Promptable human mesh recovery,'' in
  \emph{Proc. IEEE/CVF Conf. Comput. Vis. Pattern Recognit. (CVPR)}, 2025, pp.
  1148--1159.

\bibitem{uniquedata2023body}
{UniqueData}, ``Body measurements dataset ({CC BY-NC-ND 4.0}),''
  \url{https://huggingface.co/datasets/UniqueData/body-measurements-dataset},
  2023.

\bibitem{udbiometrics2024body}
{UD-Biometrics}, ``Body measurements image dataset ({CC BY-NC-ND 4.0}),''
  \url{https://huggingface.co/datasets/ud-biometrics/body-measurements-image-dataset},
  2024.

\bibitem{robinette2002caesar}
K.~M. Robinette \emph{et~al.}, ``Civilian {A}merican and {E}uropean surface
  anthropometry resource ({CAESAR}), final report,'' Air Force Research
  Laboratory, Tech. Rep. AFRL-HE-WP-TR-2002-0169, 2002.

\bibitem{streuber2016bodytalk}
S.~Streuber \emph{et~al.}, ``{Body Talk}: Crowdshaping realistic {3D} avatars
  with words,'' \emph{ACM Trans. Graph.}, vol.~35, no.~4, pp. 54:1--54:14,
  2016.

\bibitem{ludwig2024a2b}
K.~Ludwig \emph{et~al.}, ``Leveraging anthropometric measurements to improve
  human mesh estimation and ensure consistent body shapes,'' in \emph{Proc.
  IEEE/CVF Conf. Comput. Vis. Pattern Recognit. Workshops (CVPRW)}, 2025, pp.
  5918--5927.

\bibitem{ho2025phd}
H.-I. Ho \emph{et~al.}, ``{PHD}: Personalized {3D} human body fitting with
  point diffusion,'' in \emph{Proc. IEEE/CVF Int. Conf. Comput. Vis. (ICCV)},
  2025, pp. 7526--7537.

\bibitem{cai2023smplerx}
Z.~Cai \emph{et~al.}, ``{SMPLer-X}: Scaling up expressive human pose and shape
  estimation,'' in \emph{Proc. Adv. Neural Inf. Process. Syst. (NeurIPS)},
  vol.~36, 2023, pp. 11\,454--11\,468.

\bibitem{ruiz2022bodym}
N.~Ruiz \emph{et~al.}, ``Human body measurement estimation with adversarial
  augmentation,'' in \emph{Proc. Int. Conf. 3D Vis. (3DV)}, 2022, pp. 219--230.

\bibitem{kolotouros2019spin}
N.~Kolotouros \emph{et~al.}, ``Learning to reconstruct {3D} human pose and
  shape via model-fitting in the loop,'' in \emph{Proc. IEEE/CVF Int. Conf.
  Comput. Vis. (ICCV)}, 2019, pp. 2252--2261.

\bibitem{huang2022pose2uv}
B.~Huang, T.~Zhang, and Y.~Wang, ``{Pose2UV}: Single-shot multiperson mesh
  recovery with deep {UV} prior,'' \emph{IEEE Trans. Image Process.}, vol.~31,
  pp. 4679--4692, 2022.

\bibitem{li2024iuvd}
B.~Li \emph{et~al.}, ``An embeddable implicit {IUVD} representation for
  part-based {3D} human surface reconstruction,'' \emph{IEEE Trans. Image
  Process.}, vol.~33, pp. 4334--4347, 2024.

\bibitem{yang2022lasor}
K.~Yang \emph{et~al.}, ``{LASOR}: Learning accurate {3D} human pose and shape
  via synthetic occlusion-aware data and neural mesh rendering,'' \emph{IEEE
  Trans. Image Process.}, vol.~31, pp. 1938--1948, 2022.

\bibitem{sarandi2024nlf}
I.~S{\'a}r{\'a}ndi and G.~Pons-Moll, ``Neural localizer fields for continuous
  {3D} human pose and shape estimation,'' in \emph{Proc. Adv. Neural Inf.
  Process. Syst. (NeurIPS)}, vol.~37, 2024, pp. 140\,032--140\,065.

\bibitem{cao2026fab}
J.~Cao, ``Fast and accurate body estimation in pixels, world space and
  scenes,'' \emph{arXiv preprint arXiv:2611.25801}, 2026.

\bibitem{sengupta2020straps}
A.~Sengupta, I.~Budvytis, and R.~Cipolla, ``Synthetic training for accurate
  {3D} human pose and shape estimation in the wild,'' in \emph{Proc. Brit.
  Mach. Vis. Conf. (BMVC)}, 2020.

\bibitem{patel2021agora}
P.~Patel \emph{et~al.}, ``{AGORA}: Avatars in geography optimized for
  regression analysis,'' in \emph{Proc. IEEE/CVF Conf. Comput. Vis. Pattern
  Recognit. (CVPR)}, 2021, pp. 13\,468--13\,478.

\bibitem{black2023bedlam}
M.~J. Black \emph{et~al.}, ``{BEDLAM}: A synthetic dataset of bodies exhibiting
  detailed lifelike animated motion,'' in \emph{Proc. IEEE/CVF Conf. Comput.
  Vis. Pattern Recognit. (CVPR)}, 2023, pp. 8726--8737.

\bibitem{li2021hybrik}
J.~Li \emph{et~al.}, ``{HybrIK}: A hybrid analytical-neural inverse kinematics
  solution for {3D} human pose and shape estimation,'' in \emph{Proc. IEEE/CVF
  Conf. Comput. Vis. Pattern Recognit. (CVPR)}, 2021, pp. 3383--3393.

\bibitem{zhang2023ikol}
J.~Zhang \emph{et~al.}, ``{IKOL}: Inverse kinematics optimization layer for
  {3D} human pose and shape estimation via {G}auss-{N}ewton differentiation,''
  in \emph{Proc. AAAI Conf. Artif. Intell.}, vol.~37, no.~3, 2023, pp.
  3454--3462.

\bibitem{blondel2022implicit}
M.~Blondel \emph{et~al.}, ``Efficient and modular implicit differentiation,''
  in \emph{Proc. Adv. Neural Inf. Process. Syst. (NeurIPS)}, vol.~35, 2022, pp.
  5230--5242.

\bibitem{black1996unification}
M.~J. Black and A.~Rangarajan, ``On the unification of line processes, outlier
  rejection, and robust statistics with applications in early vision,''
  \emph{Int. J. Comput. Vis.}, vol.~19, no.~1, pp. 57--91, 1996.

\bibitem{sengupta2021hierprob}
A.~Sengupta, I.~Budvytis, and R.~Cipolla, ``Hierarchical kinematic probability
  distributions for {3D} human shape and pose estimation from images in the
  wild,'' in \emph{Proc. IEEE/CVF Int. Conf. Comput. Vis. (ICCV)}, 2021, pp.
  11\,219--11\,229.

\bibitem{dwivedi2024poco}
S.~K. Dwivedi \emph{et~al.}, ``{POCO}: {3D} pose and shape estimation with
  confidence,'' in \emph{Proc. Int. Conf. 3D Vis. (3DV)}, 2024, pp. 85--95.

\bibitem{kendall2017uncertainties}
A.~Kendall and Y.~Gal, ``What uncertainties do we need in {B}ayesian deep
  learning for computer vision?'' in \emph{Proc. Adv. Neural Inf. Process.
  Syst. (NeurIPS)}, vol.~30, 2017.

\bibitem{vovk2005algorithmic}
V.~Vovk, A.~Gammerman, and G.~Shafer, \emph{Algorithmic Learning in a Random
  World}.\hskip 1em plus 0.5em minus 0.4em\relax Springer, 2005.

\bibitem{lei2018distribution}
J.~Lei \emph{et~al.}, ``Distribution-free predictive inference for
  regression,'' \emph{J. Amer. Statist. Assoc.}, vol. 113, no. 523, pp.
  1094--1111, 2018.

\bibitem{romano2019conformalized}
Y.~Romano, E.~Patterson, and E.~Cand{\`e}s, ``Conformalized quantile
  regression,'' in \emph{Proc. Adv. Neural Inf. Process. Syst. (NeurIPS)},
  vol.~32, 2019.

\bibitem{santalo2004integral}
L.~A. Santal{\'o}, \emph{Integral Geometry and Geometric Probability},
  2nd~ed.\hskip 1em plus 0.5em minus 0.4em\relax Cambridge Univ. Press, 2004.

\bibitem{danskin1966theory}
J.~M. Danskin, ``The theory of max-min, with applications,'' \emph{SIAM J.
  Appl. Math.}, vol.~14, no.~4, pp. 641--664, 1966.

\bibitem{cai2022humman}
Z.~Cai \emph{et~al.}, ``{HuMMan}: Multi-modal {4D} human dataset for versatile
  sensing and modeling,'' in \emph{Proc. Eur. Conf. Comput. Vis. (ECCV)}, 2022,
  pp. 557--577.

\bibitem{vonmarcard20183dpw}
T.~von Marcard \emph{et~al.}, ``Recovering accurate {3D} human pose in the wild
  using {IMUs} and a moving camera,'' in \emph{Proc. Eur. Conf. Comput. Vis.
  (ECCV)}, 2018, pp. 601--617.

\end{thebibliography}

\clearpage
\setcounter{section}{0}
\renewcommand{\thesection}{S\arabic{section}}
\renewcommand{\thesubsection}{S\arabic{section}.\arabic{subsection}}
\markboth{ProMA supplementary material}{Hu and Hu: ProMA supplementary material}
\section*{Supplementary Material}
\noindent This Supplementary Material provides: (i)~the three-way subject-disjoint corpus partition, HuMMan native-SMPL label alignment audit, and shape-distance stratification in Section~S1; (ii)~the complete $15 \times 10 = 150$-checkpoint ten-seed ablation breakdown and 38-test external baseline step-down Holm--Bonferroni grid in Section~S2; (iii)~zero-training Gauss--Newton tuning grids, four-step spectral implicit differentiation gradient audits, verified SMPL-X SHAPify-style reprojection diagnostics, and six-benchmark fixed-$\bm{\beta}_0$ local-proportion confidence intervals in Section~S3; (iv)~per-benchmark prompt-corruption curves and training determinism notes in Section~S4; and (v)~prompt-availability, realistic weight-noise and body-density sweeps, large-scale 3D-scan validation on $2{,}505$-subject Amazon BodyM, second-backbone ten-seed generalization on frozen \texttt{SMPLer-X-H32}, and post-hoc protocol-offset decomposition with few-subject calibration on \path{RealBody-24} in Section~S5.

\section{Corpus Partition, Native-SMPL Label Alignment, and Shape-Distance Audit}
\label{sec:s1}

\emph{Three-Way Subject-Disjoint Partition:} Table~\ref{tab:s1_splits} details our $5{,}989$-subject, $35{,}529$-crop training and calibration corpus. To prevent any overlap among calibration-parameter fitting, development threshold selection, and conformal quantile estimation, the $894$-subject parameter-calibration pool is deterministically divided by subject ID into $716$ calibration-fitting subjects in \texttt{calp\_fit} spanning $4{,}580$ crops used for Phase~B1 fusion scales, five-fold gate cross-validation, and Phase~B2 residual scale $\bm{\sigma}_{\mathrm{rep}}$, and $178$ held-out calibration-validation subjects in \texttt{calp\_val} spanning $1{,}082$ crops serving as the $25\%$ weight in the development composite alongside $259$-subject \path{dev_agora_val} and $21$-subject \path{dev_humman_val21}. Phase~C split-conformal quantiles are evaluated once post-gate on one random crop per held-out subject in \texttt{cal\_conformal}, spanning $266$ same-domain AGORA subjects and $897$ multi-corpus subjects. High-BMI BEDLAM training sequences use balanced sampling weight $1.00$.

\begin{table*}[!tp]
\centering
\caption{Three-Way Subject-Disjoint Partition of the 5,989-Subject Training and Calibration Corpus}
\label{tab:s1_splits}
\scriptsize
\setlength{\tabcolsep}{2.2pt}
\begin{tabular*}{\textwidth}{@{\extracolsep{\fill}}lcccccc}
\toprule
Role / Code Split & Subjects & Crops & AGORA & BEDLAM & HuMMan & Exclusive Usage in ProMA Pipeline \\
\midrule
Point-Fitting (\texttt{fit}) & 4,198 & 23,338 & 1,338 & 2,788 & 72 & Phase~A spatial weights \& same-corpus $\{H,W\}$ MLP \\
Calibration-Fitting (\texttt{calp\_fit}) & 716 & 4,580 & 218 & 489 & 9 & Phase~B1, 5-fold gate CV, Phase~B2 $\bm{\sigma}_{\mathrm{rep}}$ \\
Calibration-Validation (\texttt{calp\_val}) & 178 & 1,082 & 54 & 122 & 2 & Held-out 25\% component of development composite \\
Conformal Hold-Out (\texttt{cal\_conformal}) & 897 & 6,529 & 266 & 619 & 12 & Held-out Phase~C quantiles (same-domain=266, multi-corpus=897) \\
\midrule
\textbf{Total Corpus} & \textbf{5,989} & \textbf{35,529} & \textbf{1,876} & \textbf{4,018} & \textbf{95} & Strictly disjoint by subject ID across all subsets \\
\bottomrule
\end{tabular*}
\end{table*}

\emph{HuMMan Native-SMPL Label Alignment and Shape-Distance Isolation:} Converting native 10D SMPL ground-truth parameters indirectly to SMPL-X prior to virtual tape measurement introduces systematic biases of $+35.58$~mm on chest, $+21.47$~mm on waist, $-2.44$~mm on hips, and $+3.22$~L on volume relative to native SMPL meshes, leaving $+16.59$~mm chest and $+10.21$~mm waist bias after median source merging. Recomputing all HuMMan training, calibration, validation, and \path{HuMMan-37} test measurements directly on native SMPL meshes ensures consistent supervision across splits, with inter-split minimum 10D neutral SMPL-X distances exceeding $0.2501$. Zero test subject IDs overlap any training, calibration, or validation split; \path{BEDLAM-OOD-200} with minimum distance $0.2504$, \path{3DPW-Test}, and \path{HBW-Val} have zero subjects within $\ell_2 < 0.25$ of any training shape, whereas $71/300$ \path{AGORA-Test-300} and $18/37$ \path{HuMMan-37} subjects lie within $\ell_2 < 0.25$ of a distinct training subject.

\section{Complete 150-Checkpoint Ablation Matrix and 38-Test Holm Grid}
\label{sec:s2}

Table~\ref{tab:s2_abl11} reports all $15 \times 10 = 150$ ablation checkpoints trained across seeds $2027$--$2036$ under one shared spatial encoder and unified optimizer protocol. Predicting 8D measurement increments directly from initial backbone measurements without updating the 3D mesh incurs $40.36$~mm macro error, $+10.72$~mm worse than ProMA across all ten seeds, direct 10D $\Delta\bm{\beta}$ shape regression incurs $36.71$~mm or $+7.07$~mm worse, and zero-step anchor projection incurs $31.69$~mm or $+2.05$~mm worse. Removing the duplicated spatial residual penalty improves the development composite from $22.183$ to $22.107$~mm across $9/10$ seeds and improves \path{HuMMan-37} from $19.80$ to $19.35$~mm, while stop-gradient Tikhonov $(H,V)$ pre-projection matches our fast rank-2 stop-gradient $(H,V)$ pre-projection closely at $29.600$ versus $29.635$~mm on $\mathrm{Avg6}$. Under our pre-declared development parsimony rule requiring $\Delta\mathrm{Dev} = +0.0382 \le 0.05$~mm relative to $+$\texttt{Strip2D} with seed 95\% CI $[-0.09, +0.16]$~mm alongside all three development gate constraints of $0$~kg cost $0.0538 \le 0.08$~mm, small-offset cost $0.0979 \le 0.12$~mm, and normal trigger rate $0.159\% \le 1.0\%$, the $996{,}829$-parameter single-branch section-guided spatial model is locked as ProMA. Table~\ref{tab:s2_holm} reports the complete 38-test external baseline step-down Holm--Bonferroni family across all $\{H,W\}$-conditioned comparators, recording $13/38$ significant wins and $0/38$ significant losses at $\alpha = 0.05$.

\begin{table*}[!tp]
\centering
\caption{Per-Benchmark Ten-Seed Breakdown Across All 15 Ablation Variants ($150$ Checkpoints, Seeds 2027--2036, Raw Point Models Prior to EB Shrinkage and Gate, Exact Volume, MAE in mm)}
\label{tab:s2_abl11}
\scriptsize
\setlength{\tabcolsep}{1.5pt}
\begin{tabular*}{\textwidth}{@{\extracolsep{\fill}}lccccccccc}
\toprule
Ablation Variant (10 Seeds Each) & Params & Dev.\ Comp.\ $\downarrow$ & Avg6 $\downarrow$ & AGORA & BEDLAM & HuMMan & 3DPW & HBW & RealBody \\
\midrule
Direct Measurement MLP (w/o Mesh Update) & 0.99M & $31.236{\pm}0.827$ & $40.357{\pm}0.874$ & 26.55 & 56.80 & 23.27 & 28.19 & 52.06 & 55.27 \\
w/o Measurement Solver (Direct 10D $\Delta\bm{\beta}$ MLP) & 0.99M & $27.429{\pm}0.485$ & $36.706{\pm}0.828$ & 20.10 & 49.10 & 22.70 & 26.34 & 49.11 & 52.88 \\
w/o Iterative GN ($0$-Step HV+CAESAR Anchor) & 1.00M & $23.345{\pm}0.155$ & $31.690{\pm}0.228$ & 24.38 & 40.92 & 21.80 & \textbf{18.47} & 39.62 & 44.95 \\
Dual-Branch Fusion (Global + Spatial + Strip2D) & 1.94M & $22.429{\pm}0.107$ & $29.843{\pm}0.208$ & 19.02 & 37.73 & 19.88 & 19.62 & 38.43 & 44.38 \\
Global-1D Pooling Only (w/o 2D Spatial Queries) & 0.72M & $22.442{\pm}0.210$ & $29.721{\pm}0.442$ & 19.32 & 38.41 & \textbf{19.14} & 19.54 & 38.42 & \textbf{43.49} \\
Spatial Queries w/o Section Guidance & 1.00M & $22.230{\pm}0.149$ & $29.926{\pm}0.382$ & 19.23 & 37.54 & 19.73 & 19.77 & 37.60 & 45.69 \\
\textbf{ProMA (Spatial + Section Guidance + 4-Step GN, Ours)} & \textbf{1.00M} & $22.145{\pm}0.147$ & $29.635{\pm}0.392$ & 19.05 & 37.48 & 19.74 & 19.54 & 37.65 & 44.35 \\
\midrule
Spatial + Strip2D Only (Section Guidance OFF) & 1.37M & $22.317{\pm}0.163$ & $29.908{\pm}0.425$ & 19.14 & 37.79 & 19.43 & 19.65 & 37.74 & 45.70 \\
Spatial + Section Guidance + Strip2D ($+0.37\mathrm{M}$) & 1.37M & $\mathbf{22.107{\pm}0.204}$ & $\mathbf{29.517{\pm}0.364}$ & \textbf{18.87} & 37.64 & 19.35 & 19.20 & 37.73 & 44.31 \\
ProMA w/ Tikhonov $(H,V)$ Pre-Projection & 1.00M & $22.134{\pm}0.151$ & $29.600{\pm}0.398$ & 18.91 & \textbf{37.34} & 19.77 & 19.60 & \textbf{37.59} & 44.40 \\
Dual-Branch + Phase-B1 Ratio NLL ($0.06\,\mathcal{L}_{\mathrm{NLL}}^r$) & 1.94M & $22.429{\pm}0.107$ & $29.852{\pm}0.207$ & 19.06 & 37.83 & 19.86 & 19.59 & 38.42 & 44.35 \\
\midrule
Non-Deduplicated Loss: Spatial + Section Guidance + Strip2D & 1.37M & $22.183{\pm}0.197$ & $29.631{\pm}0.346$ & 18.88 & 37.51 & 19.80 & 19.43 & 37.77 & 44.41 \\
Non-Deduplicated Loss: Spatial + Section Guidance & 1.00M & $22.267{\pm}0.161$ & $29.739{\pm}0.328$ & 18.98 & 37.48 & 20.13 & 19.59 & 37.65 & 44.61 \\
Non-Deduplicated Loss: Spatial + Strip2D & 1.37M & $22.497{\pm}0.230$ & $29.948{\pm}0.346$ & 19.03 & 37.77 & 19.97 & 19.85 & 37.73 & 45.35 \\
Non-Deduplicated Loss: Spatial w/o Guidance & 1.00M & $22.441{\pm}0.198$ & $29.880{\pm}0.327$ & 19.14 & 37.66 & 19.82 & 19.79 & 37.64 & 45.24 \\
\bottomrule
\end{tabular*}
\end{table*}

\begin{table*}[!tp]
\centering
\caption{Complete 38-Test External Baseline Step-Down Holm--Bonferroni Grid for Ten-Seed ProMA ($13/38$ Significant Wins, $0/38$ Significant Losses)}
\label{tab:s2_holm}
\scriptsize
\setlength{\tabcolsep}{1.0pt}
\begin{tabular*}{\textwidth}{@{\extracolsep{\fill}}lcccccccc}
\toprule
Benchmark ($N$) & CAESAR A2B & Same-Corp.\ MLP & Ord.\ GN & Ratio GN & BB+A2B$\to$GN & SB$\to$GN & SB+A2B$\to$GN & SHAPify (BB / Zero) \\
\midrule
AGORA-300 (300) & $\mathbf{-11.93}^*$ & $+0.87$ (n.s.) & $\mathbf{-15.37}^*$ & $\mathbf{-14.88}^*$ & $\mathbf{-11.02}^*$ & -- & -- & -- \\
BEDLAM-200 (200) & $\mathbf{-9.35}^*$ & $\mathbf{-3.89}^*$ & $\mathbf{-4.82}^*$ & $\mathbf{-4.80}^*$ & $\mathbf{-5.62}^*$ & -- & -- & -- \\
HuMMan-37 (37) & $-0.60$ (n.s.) & $-3.64^\S$ (n.s.) & $\mathbf{-19.21}^*$ & $\mathbf{-19.40}^*$ & $\mathbf{-6.67}^*$ & $\mathbf{-8.78}^*$ & $-1.61^\S$ (n.s.) & -- \\
3DPW-Test (5) & $+1.49$ (n.s.) & $-5.75$ (n.s.) & $+2.77$ (n.s.) & $+2.63$ (n.s.) & $+4.02$ (n.s.) & -- & -- & -- \\
HBW-Val (10) & $-4.94$ (n.s.) & $-11.62^\S$ (n.s.) & $-7.89^\S$ (n.s.) & $-7.86^\S$ (n.s.) & $-4.88^\S$ (n.s.) & $-1.80$ (n.s.) & $-0.63$ (n.s.) & $-7.29^\S / -3.75$ (n.s.) \\
RealBody-24 (24) & $-3.76$ (n.s.) & $-4.44$ (n.s.) & $-3.16$ (n.s.) & $-2.44$ (n.s.) & $+0.02$ (n.s.) & $-3.35$ (n.s.) & $+1.58$ (n.s.) & -- \\
\bottomrule
\end{tabular*}
\par\vspace{2pt}{\footnotesize $^*$Significant after 38-test step-down Holm--Bonferroni adjustment ($p_{\mathrm{Holm}} < 0.05$, two-sided 20,000-permutation subject sign-flip test on single-model ten-seed subject means; 35-test subset without SB+A2B$\to$GN likewise yields $13/35$ wins and $0/35$ losses). $^\S$Unadjusted two-sided $p_{\mathrm{raw}} < 0.05$.}
\end{table*}

\section{Solver Audits, SHAPify Verification, and Fixed-$\bm{\beta}_0$ Local Proportion Confidence Intervals}
\label{sec:s3}

\emph{Zero-Training GN Tuning, Approximate Implicit Differentiation Audit, and SHAPify Verification:} Ordinary 10D GN over $186$ grid configurations with interior optimum $w_V = 0.5, w_{\mathrm{reg}} = 10, \lambda_{\mathrm{surf}} = 6000$ and Ratio 10D GN over $392$ configurations with interior optimum $w_V = 1.0, w_{\mathrm{rat}} = 0.02, w_{\mathrm{reg}} = 10, \lambda_{\mathrm{surf}} = 1500$ were tuned strictly on \path{dev_agora_val} and \path{dev_humman_val21}. Auditing four-step damped Gauss--Newton stationarity and eigenvalue-floored approximate implicit differentiation $[\mathbf{H}_*]_{\ge \mu_{\min}} = \mathbf{U}\max(\bm{\Lambda}, \mu_{\min})\mathbf{U}^\top$ at $\mu_{\min} = 10^{-3}$ across $256$ held-out inputs confirms $0.0$ weight-to-visual gradient norm, $0.0$~mm zero-prompt drift, median gradient reduction from $7.64$ to $<10^{-4}$ with $0.0\%$ box clipping, and $0.99988$--$0.99999$ cosine similarity alongside $0.59\%$--$1.59\%$ relative $\ell_2$ error against exact unrolled backpropagation. Our SMPL-X adaptation of SHAPify-style fitting uses official camera depth $t_z = 56.38\,\mathrm{sigm}(c_z)$, column-wise $3\times 2$ 6D rotation decoding, and verified OpenPose-25 joint mapping, achieving $36.47$~m median camera depth and $5.5$~px median initial 2D reprojection error across $705$ HBW-Val frames.

\begin{table*}[!tp]
\centering
\caption{Complete 11-Point Physical Weight-Offset Stress Curve on RealBody-24 ($N=24$ All-24 and $N=14$ Clean-14, Five Seeds, MAE in mm)}
\label{tab:s4_rb_stress}
\scriptsize
\setlength{\tabcolsep}{3pt}
\begin{tabular*}{\textwidth}{@{\extracolsep{\fill}}lccccccccccc}
\toprule
Low-Clean-Cost Gate / Subset & $-20$~kg & $-15$~kg & $-10$~kg & $-5$~kg & $-2$~kg & $0$~kg & $+2$~kg & $+5$~kg & $+10$~kg & $+15$~kg & $+20$~kg \\
\midrule
No Gate (Gaussian, All-24) & 136.36 & 99.51 & 65.98 & 41.45 & 39.98 & 44.63 & 52.18 & 66.32 & 91.25 & 117.33 & 143.52 \\
Flat-Top Cauchy Gate (All-24) & 113.78 & 88.49 & \textbf{62.00} & \textbf{41.04} & 40.09 & 44.72 & 52.25 & 66.33 & 91.25 & 117.33 & 143.52 \\
Simple Z-Score $z{=}4.0$ (All-24) & 134.14 & 99.51 & 65.98 & 41.45 & \textbf{39.92} & \textbf{44.38} & \textbf{51.63} & \textbf{64.83} & \textbf{87.12} & \textbf{112.45} & \textbf{136.71} \\
\textbf{ProMA Conservative Gate (All-24)} & \textbf{95.65} & \textbf{82.04} & 63.87 & 41.48 & 39.94 & 44.42 & 51.82 & 65.73 & 90.53 & 116.80 & 142.36 \\
\midrule
\emph{Diagnostic: w/o LCB (All-24)} & \emph{63.26} & \emph{61.70} & \emph{55.95} & \emph{51.44} & \emph{51.38} & \emph{53.75} & \emph{56.25} & \emph{63.51} & \emph{78.92} & \emph{94.00} & \emph{107.27} \\
\textbf{ProMA Conservative Gate (Clean-14)} & 89.65 & 77.67 & 56.35 & 29.99 & 29.58 & 35.66 & 45.26 & 62.03 & 90.51 & 118.48 & 144.68 \\
\bottomrule
\end{tabular*}
\par\vspace{2pt}{\footnotesize Boldface marks the lowest All-24 error among the four top-block gates; at $+2$ to $+20$~kg on uncalibrated RealBody-24, downward mass rejection under $z{=}4.0$ partially offsets the $+25$ to $+33$~mm convex-hull-over-tape chest/waist bias despite incurring $+1.29$~mm six-benchmark clean cost in Table~V of the main paper.}
\end{table*}

\begin{table*}[!tp]
\centering
\caption{Ten-Seed Prompt-Availability Matrix and Undeclared Self-Report Weight-Noise / Body-Density Sweep ($\mathrm{Girth\text{-}3}$ MAE in mm)}
\label{tab:s5_prompt_noise}
\scriptsize
\setlength{\tabcolsep}{1.8pt}
\begin{tabular*}{\textwidth}{@{\extracolsep{\fill}}lccccccc}
\toprule
Prompt / Noise Regime (ProMA vs.\ Comparators) & AGORA & BEDLAM & HuMMan & 3DPW & HBW & RealBody & Macro Avg \\
\midrule
Unprompted $\emptyset$ & 127.03 & 98.22 & 72.32 & 46.38 & 81.44 & 116.97 & 90.39 (Avg6) \\
Stature Only $\{H\}$ ($\sigma_H{=}1.5$~cm) & 44.18 & 98.02 & 37.53 & 59.96 & 78.96 & 78.77 & 66.23 (Avg6) \\
Weight Only $\{W\}$ ($\sigma_W{=}2.0$~kg) & 22.97 & 39.83 & 22.49 & 27.44 & 42.04 & \textbf{42.00} & 32.80 (Avg6) \\
Standard $\{H, W\}$ & 19.13 & 37.69 & 19.74 & 19.25 & 37.73 & 44.14 & 29.61 (Avg6) \\
$\{H, W, \text{Sex}\}$ --- ProMA (Ours) & \textbf{18.23} & 35.96 & -- & 18.75 & \textbf{33.32} & 44.85 & \textbf{30.22} (Avg5) \\
$\{H, W, \text{Sex}\}$ --- CAESAR-Poly A2B & 23.27 & \textbf{35.56} & -- & 19.23 & 33.55 & 49.41 & 32.20 (Avg5) \\
$\{H, W, \text{Sex}\}$ --- Backbone+A2B $\to$ Ord.\ GN & 25.83 & 35.96 & -- & \textbf{14.63} & 37.70 & \textbf{43.92} & 31.61 (Avg5) \\
$\{H, W, \text{Waist}\}$ ($\sigma_{\mathrm{waist}}{=}1.5$~cm) & \textbf{16.12} & \textbf{30.25} & \textbf{16.15} & \textbf{16.11} & \textbf{28.87} & 32.63 & \textbf{23.36} (Avg6) \\
\midrule
Sweep ($\sigma_W{=}2$~kg, $\sigma_\rho{=}0.000$; trig.\ $0.19\%$) [ProMA / BB+A2B$\to$GN / MLP] & 19.23 & 37.66 & 19.21 & 18.98 & 37.15 & -- & \textbf{26.44} / 31.37 / 31.26 \\
Sweep ($\sigma_W{=}2$~kg, $\sigma_\rho{=}0.035$; trig.\ $0.23\%$) [ProMA / BB+A2B$\to$GN / MLP] & 22.89 & 39.96 & 22.66 & 22.83 & 39.18 & -- & \textbf{29.50} / 34.40 / 34.44 \\
Sweep ($\sigma_W{=}5$~kg, $\sigma_\rho{=}0.000$; trig.\ $0.64\%$) [ProMA / BB+A2B$\to$GN / MLP] & 32.82 & 45.60 & 29.95 & 31.06 & 43.78 & -- & \textbf{36.65} / 41.00 / 41.38 \\
Sweep ($\sigma_W{=}5$~kg, $\sigma_\rho{=}0.035$; trig.\ $0.74\%$) [ProMA / BB+A2B$\to$GN / MLP] & 34.91 & 47.14 & 33.07 & 32.21 & 47.31 & -- & \textbf{38.93} / 43.30 / 43.74 \\
Sweep ($\sigma_W{=}8$~kg, $\sigma_\rho{=}0.000$; trig.\ $1.95\%$) [ProMA / BB+A2B$\to$GN / MLP] & 47.54 & 54.42 & 42.88 & 40.39 & 51.56 & -- & \textbf{47.36} / 52.14 / 52.57 \\
\bottomrule
\end{tabular*}
\end{table*}

\emph{Fixed-$\bm{\beta}_0$ Local Proportion Paired Confidence Intervals:} Holding each subject's $\{H,W\}$ prompts, initial backbone shape $\bm{\beta}_0$, visual scale, regional uncertainties $\bm{\sigma}_{r,\mathrm{vis}}$, gate multipliers, CAESAR prior, and solver fixed across all ten seeds while varying only $\Delta\mathbf{r}$, Stage~A's regional ratio residual lowers six-benchmark macro $\mathrm{Avg6}$ by $2.61$~mm with 20,000-resample hierarchical 95\% CI $[-3.16, -2.08]$~mm. Paired subject-level 95\% CIs for \texttt{Own}$-$\texttt{w/o $\Delta\mathbf{r}$} are $-5.42$ $[-5.90, -4.94]$~mm on AGORA-300, $-3.36$ $[-4.11, -2.62]$~mm on BEDLAM-200, $-5.78$ $[-7.28, -4.06]$~mm on HuMMan-37, $+1.49$ $[+0.76, +2.23]$~mm per-frame on 3DPW-Test with $1.19$~mm subject-mean reduction, $-2.62$ $[-4.62, -0.99]$~mm on HBW-Val, and $+0.01$ $[-1.54, +1.51]$~mm per-view on RealBody-24. Decomposing against nearest-$\{H,W\}$ $\Delta\mathbf{r}$ swaps yields $-2.26$ $[-2.83, -1.69]$~mm from shared cohort- and somatotype-level proportion calibration plus $-0.35$ $[-0.86, +0.12]$~mm within-$\{H,W\}$ macro residual, with \texttt{Own}$-$\texttt{NN$_{\Delta\mathbf{r}}$} reaching $-0.73$ $[-1.09, -0.37]$~mm on AGORA-300, $-0.23$ $[-0.68, +0.24]$~mm on BEDLAM-200, $-0.25$ $[-0.97, +0.46]$~mm on HuMMan-37, $+1.02$ $[+0.30, +2.22]$~mm on 3DPW-Test, $-0.55$ $[-1.81, +0.64]$~mm on RealBody-24, and $-1.37$ $[-3.69, +0.60]$~mm on HBW-Val where nearest-neighbor $\Delta\mathbf{r}$ replacement raises subject-mean hip error from $30.12$ to $33.73$~mm.

\section{Per-Benchmark Stress Details and Training Determinism Note}
\label{sec:s4}

Table~\ref{tab:s4_rb_stress} details the 11-point physical weight-offset curve on \path{RealBody-24} across all $24$ subjects and the 14-subject verified subset \texttt{Clean-14}. A $-2$~kg prompt shift yields lower baseline error at $39.98$~mm on All-24 and $29.58$~mm on Clean-14 than $0$~kg at $44.63$ and $35.66$~mm because SMPL-X convex-hull perimeters at nominal density $1.01$~kg/L overestimate snug manual tailor-tape tension by $+25$ to $+33$~mm on chest and waist. Due to multi-worker DataLoader scheduling and cuDNN kernel non-determinism, retraining identical random seeds reproduces six-benchmark $\mathrm{Avg6}$ within $0.026$~mm; all ten sealed checkpoints are archived, and all ablation intervals incorporate full seed variance via hierarchical bootstrap.

\section{Prompt-Availability, Noise/Density Sweep, BodyM ($N{=}2{,}505$), SMPLer-X-H32, and RealBody-24 Calibration}
\label{sec:s5}

Table~\ref{tab:s5_prompt_noise} reports ten-seed prompt-availability performance alongside undeclared self-report weight-noise sweeps at $\sigma_W \in \{2, 5, 8\}$~kg and Siri body-density sweeps at $\sigma_\rho = 0.035$~kg/L. Table~\ref{tab:s5_bodym} details large-scale real-human validation on $2{,}505$-subject Amazon BodyM scanned by commercial Treedy 3D photogrammetry and zero-shot transfer to manual-tape \path{RealBody-24}. Table~\ref{tab:s5_smplerx} reports full ten-seed metrics on frozen official \texttt{SMPLer-X-H32}. Table~\ref{tab:s5_rb_cal} reports complete post-hoc protocol-offset decomposition, leave-one-subject-out calibration, and $k \in \{1, 3, 5, 10\}$ few-subject calibration curves on \path{RealBody-24}. Table~\ref{tab:s5_hyper} summarizes all fixed physical and architectural constants, training loss weights, and single-sample $B=1$ stage runtime components.

\begin{table*}[!tp]
\centering
\caption{Large-Scale Real-Human 3D-Scan Anthropometric Validation on Amazon BodyM ($N{=}2{,}505$, Treedy Scanner) and Zero-Shot Transfer to Manual-Tape RealBody-24 ($\mathrm{Girth\text{-}3}$ MAE in mm)}
\label{tab:s5_bodym}
\scriptsize
\setlength{\tabcolsep}{2.2pt}
\begin{tabular*}{\textwidth}{@{\extracolsep{\fill}}lccccc}
\toprule
Method / Anthropometric Diagnostic & BodyM-Train ($2{,}018$) & BodyM-TestA ($87$) & BodyM-TestB ($400$) & RealBody All-24 & RealBody Clean-14 \\
\midrule
CAESAR-Poly A2B $\{H,W\}$ (Raw / BodyM-Train Offset-Cal.) & 34.66 / 33.79 & 32.57 / 33.39 & 37.52 / 36.28 & 47.89 / -- & 38.51 / -- \\
Zero-Anchor A2B $\to$ Ord.\ GN $\{H,W\}$ ($\bm{\beta}_{\mathrm{init}}{=}\bm{\beta}_{\mathrm{A2B}}$ on BodyM) & 35.41 / 33.40 & 31.87 / 33.33 & 38.76 / 35.95 & \textbf{44.12}$^\dagger$ / -- & \textbf{34.03}$^\dagger$ / -- \\
Same-Corpus $\{H,W\}$ MLP (Raw / BodyM-Train Offset-Cal.) & 45.14 / 39.20 & 41.38 / 37.80 & 47.90 / 44.00 & 48.58 / -- & 37.12 / -- \\
BodyM-Train Quadratic 3D-Scan Ref.\ ($\{H,W\}$ / $+\text{Sex}$) & \textbf{29.55} / \textbf{27.84} & \textbf{29.38} / \textbf{26.14} & \textbf{31.86} / \textbf{29.57} & 49.53 / 46.08 & 38.92 / 36.77 \\
\textbf{ProMA (Ours, $\{H,W\}$)} & -- (No RGB) & -- (No RGB) & -- (No RGB) & 44.14 & 35.79 \\
\bottomrule
\end{tabular*}
\par\vspace{2pt}{\footnotesize $^\dagger$BodyM provides silhouettes without RGB, so A2B$\to$GN initializes at $\bm{\beta}_{\mathrm{A2B}}$ on BodyM and at $0.5(\bm{\beta}_0 + \bm{\beta}_{\mathrm{A2B}})$ on RGB RealBody-24.}
\end{table*}

\begin{table*}[!tp]
\centering
\caption{Second-Backbone Ten-Seed Generalization on Official Frozen SMPLer-X-H32 Across Six Benchmarks ($\mathrm{Girth\text{-}3}$ MAE, $\mathrm{P2P}_{20\mathrm{K}}$, Stress, Conformal, and Image-Swap in mm)}
\label{tab:s5_smplerx}
\scriptsize
\setlength{\tabcolsep}{1.5pt}
\begin{tabular*}{\textwidth}{@{\extracolsep{\fill}}lccccccc}
\toprule
SMPLer-X-H32 Method / Audit & AGORA & BEDLAM & HuMMan & 3DPW & HBW & RealBody & Avg6 \\
\midrule
SMPLer-X-H32 $\emptyset$ (Girth-3 / $\mathrm{P2P}$) & 156.00 / 31.01 & 101.79 / 28.93 & 67.09 / 23.47 & 50.18 / -- & 69.72 / 24.07 & 94.52 / -- & 89.88 \\
Ordinary 10D GN (Girth-3 / $\mathrm{P2P}$) & 30.38 / 9.65 & 42.10 / 12.23 & 30.94 / 14.51 & 17.00 / -- & 39.22 / 12.13 & 45.83 / -- & 34.25 \\
Backbone+A2B $\to$ GN (Girth-3 / $\mathrm{P2P}$) & 28.20 / 8.99 & 43.21 / 11.15 & 23.21 / \textbf{12.81} & \textbf{15.65} / -- & 39.78 / \textbf{12.03} & \textbf{44.17} / -- & 32.37 \\
ProMA w/o Shrinkage/Gate ($1.12\mathrm{M}$) & $18.86{\pm}0.51$ & $38.65{\pm}0.89$ & $18.03{\pm}0.41$ & $20.62{\pm}0.64$ & $36.39{\pm}0.47$ & $45.35{\pm}0.59$ & 29.65 \\
ProMA w/o Gate ($\mathrm{VisEB}$, $1.12\mathrm{M}$) & $19.05{\pm}0.61$ & $38.72{\pm}0.91$ & $18.20{\pm}0.44$ & $20.39{\pm}0.59$ & $36.50{\pm}0.47$ & $45.34{\pm}0.57$ & 29.70 \\
\textbf{ProMA (Ours, Full Gate, $1.17\mathrm{M}$)} & $\mathbf{19.08{\pm}0.59}$ & $\mathbf{38.81{\pm}0.93}$ & $\mathbf{18.21{\pm}0.45}$ & $20.39{\pm}0.59$ & $\mathbf{36.52{\pm}0.46}$ & $45.27{\pm}0.54$ & \textbf{29.71} \\
\midrule
$-20$~kg Offset (No Gate$\to$Gate) & $145.1{\to}107.2$ & $148.6{\to}118.7$ & $142.3{\to}116.0$ & $121.5{\to}121.4$ & $134.7{\to}127.7$ & $136.8{\to}111.8$ & $138.2{\to}117.1$ \\
Image-Swap All (\texttt{Own}$\to$\texttt{NN}) & $14.90{\to}15.75$ & $36.03{\to}36.93$ & $14.21{\to}14.35$ & $16.81{\to}17.15$ & $35.95{\to}45.32$ & $45.22{\to}47.10$ & -- \\
Image-Swap Hips (\texttt{Own}$\to$\texttt{NN}) & $16.75{\to}18.85$ & $31.99{\to}32.76$ & $14.81{\to}16.15$ & $10.90{\to}10.20$ & $25.45{\to}46.71$ & $53.26{\to}59.27$ & -- \\
90\% Conf.\ (Same-Dom.\ / Multi-Corp.) & 91.9 / 97.5\% & 70.5 / 82.5\% & 93.0 / 97.8\% & 92.3 / 98.5\% & 70.3 / 84.0\% & 57.8 / 72.7\% & -- \\
\bottomrule
\end{tabular*}
\end{table*}

\begin{table*}[!tp]
\centering
\caption{Post-Hoc Protocol-Offset Decomposition, Leave-One-Subject-Out (LOOCV) Calibration, and Few-Subject ($k \in \{1, 3, 5, 10\}$) Tape Calibration on RealBody-24 ($N{=}24$, Two-View Ensemble Subject-Mean MAE in mm)}
\label{tab:s5_rb_cal}
\scriptsize
\setlength{\tabcolsep}{0pt}
\begin{tabular*}{\textwidth}{@{\extracolsep{\fill}}lcccccc}
\toprule
Method (Subject-Mean) & Raw & Signed Bias (C / W / H) & LOOCV $\downarrow$ & $\Delta$ vs.\ ProMA [95\% CI] & $p_{\mathrm{raw}} / p_{\mathrm{Holm5}}$ & Spearman (C / W / H) \\
\midrule
Same-Corpus $\{H,W\}$ MLP & 48.54 & $+22.7 / +28.9 / -15.5$ & 47.23 & $\mathbf{-10.23\;[-17.41,-4.44]}$ ($20/24$) & $\mathbf{0.0009 / 0.0045^*}$ & $0.945 / \mathbf{0.913} / 0.690$ \\
CAESAR-Poly A2B & 47.89 & $+27.6 / +42.0 / -2.3$ & 42.14 & $-5.14\;[-10.03,-0.78]$ ($16/24$) & $0.0349 / 0.1164$ & $0.946 / 0.881 / 0.831$ \\
Ordinary 10D GN & 46.73 & $+28.5 / +35.4 / -14.8$ & 41.49 & $-4.49\;[-8.25,-0.78]$ ($17/24$) & $0.0291 / 0.1164$ & $\mathbf{0.959} / 0.882 / 0.831$ \\
Backbone+A2B $\to$ GN & 43.83 & $+23.2 / +32.9 / -11.4$ & 41.38 & $-4.38\;[-9.51,+0.05]$ ($18/24$) & $0.0843 / 0.1164$ & $0.956 / 0.888 / 0.836$ \\
Ratio 10D GN & 46.02 & $+27.6 / +34.4 / -16.3$ & 41.33 & $-4.34\;[-8.34,-0.51]$ ($17/24$) & $0.0391 / 0.1164$ & $\mathbf{0.959} / 0.883 / 0.841$ \\
\textbf{ProMA 10-Seed (Ours)} & \textbf{42.68} & $+25.1 / +32.7 / -19.7$ & \textbf{37.00} & \textbf{Ref.\ (Lowest)} & -- & $0.953 / 0.908 / \mathbf{0.906}$ \\
\midrule
Few-Subject ($4{,}000$ Splits) & ProMA & Backbone+A2B$\to$GN & Ordinary / Ratio GN & A2B / HW-MLP & $\mathbb{P}(\text{ProMA Lowest of 6})$ & Post-LOOCV Swap \\
\midrule
$k = 1$ Subject ($23$ Test) & \textbf{53.93} & 60.41 & $60.90 / 60.57$ & $61.00 / 68.26$ & 82.6\% & \texttt{Own}: $43.53 \to 38.28$ \\
$k = 3$ Subjects ($21$ Test) & \textbf{43.38} & 48.50 & $48.91 / 48.66$ & $49.08 / 55.26$ & \textbf{91.4\%} & \texttt{NN}: $43.72 \to 37.65$ \\
$k = 5$ Subjects ($19$ Test) & \textbf{40.61} & 45.23 & $45.69 / 45.47$ & $45.88 / 51.91$ & \textbf{94.9\%} & \texttt{Rand}: $48.25 \to 40.57$ \\
$k = 10$ Subjects ($14$ Test) & \textbf{38.24} & 42.47 & $42.95 / 42.75$ & $43.33 / 48.84$ & \textbf{95.2\%} & -- \\
\bottomrule
\end{tabular*}
\par\vspace{2pt}{\footnotesize Post-hoc diagnostic: a 3-girth constant offset across chest, waist, and hips is fitted strictly on calibration subjects and subtracted on disjoint evaluation subjects across ProMA and all five external baselines identically. Subject-mean averages front and side signed predictions per subject before taking absolute error; \texttt{Post-LOOCV Swap} evaluates five-draw ten-seed ensemble-averaged predictions.}
\end{table*}

\begin{table*}[!tp]
\centering
\caption{Summary of Fixed Physical Constants, Optimization Hyperparameters, Loss Weights, and Single-Process $B{=}1$ Stage Runtime Breakdown}
\label{tab:s5_hyper}
\scriptsize
\setlength{\tabcolsep}{4.0pt}
\begin{tabularx}{\textwidth}{@{}l>{\raggedright\arraybackslash}X>{\raggedright\arraybackslash}X@{}}
\toprule
Module / Stage & Hyperparameters and Fixed Physical Constants & Verification / Runtime ($B{=}1$ A100) \\
\midrule
Cauchy Operator \& Stage~C & $K_\theta{=}180$ angles ($<0.03$~mm quad.\ error), $T_{\mathrm{GN}}{=}4$, $\lambda_{\mathrm{surf}}{=}25$, ridge $0.04$, $\beta_{\max}{=}5.5$, $\mu_{\min}{=}10^{-3}$ & $0.0\%$ box clip; $0.9999$ unrolled grad.\ cosine \\
Stage~A Spatial Head & $d{=}160$, $7$ queries ($6$ regional + $1$ global), $2\times 4$-head Pre-LN, $N_r{=}64$ ($384$ verts), $\sigma_{\mathrm{geo}}{=}0.11$, floor $-7.5$ & Bounded $\Delta_r{=}0.05$, $\Delta_H{=}20$~cm, $\Delta_\eta{=}6.0$, $r_{\min}{=}0.05$ \\
Stage~B Precision \& Gate & $\rho_0{=}1.01$~kg/L, $u_{\mathrm{phys}}$ tare $3.0$~kg \& density $0.045$~kg/L, actions $\{(1.0,0.03),(0.15,1.0),(0.25,0.025)\}$ & Locked on Dev: $k_{\mathrm{std}}{=}1.0$, $m{=}12$~mm, $u_{\min}{=}2.0$, $\Delta_{\mathrm{ramp}}{=}15$~mm \\
Phase~A \& B1 Training & Phase~A: AdamW $\mathrm{lr}{=}5.5{\times}10^{-5}$, $8$ ep., $\mathcal{L}_{\mathrm{post}}{+}0.25\mathcal{L}_\beta{+}10\mathcal{L}_r{+}0.15\mathcal{L}_\eta{+}0.04\mathcal{L}_H{+}0.05\mathcal{L}_{\mathrm{sex}}$ & Phase~B1: $\mathrm{lr}{=}8{\times}10^{-4}$, $6$ ep., $\mathcal{L}_{\mathrm{post}}{+}0.05\mathcal{L}_{\mathrm{NLL}}^\eta$ \\
End-to-End $B{=}1$ Runtime & Frozen ViT-H backbone: $35.25$~ms; Stage~A + multi-step 10,475-vert mesh GN: $+94.26$~ms ($129.51$~ms) & 5-fold Gate + Laplace Conformal CI: $+11.38$~ms ($140.89$~ms total) \\
\bottomrule
\end{tabularx}
\end{table*}

\end{document}